\documentclass{article}

\usepackage{microtype}
\usepackage{graphicx}
\usepackage{subfigure}
\usepackage{booktabs}
\usepackage{pgf}
\usepackage[hypertexnames=false]{hyperref}

\usepackage{icml2025}

\makeatletter
\gdef\isaccepted{1}
\renewcommand{\Notice@String}{Preprint.}
\makeatother

\usepackage{amsmath}
\usepackage{amssymb}
\usepackage{mathtools}
\usepackage{amsthm}

\usepackage[capitalize,noabbrev]{cleveref}

\theoremstyle{plain}

\theoremstyle{definition}

\theoremstyle{remark}

\icmltitlerunning{Fragile Parameters}

\hypersetup{
    pdftitle={Fragile Parameters},
    pdfauthor={Vladimir Lukin and Mikhail Mironov},
    pdfsubject={Preprint}
}

\begin{document}

\twocolumn[
\icmltitle{Fragile Parameters}

\begin{icmlauthorlist}
\icmlauthor{Vladimir Lukin}{ind}
\icmlauthor{Mikhail Mironov}{ind}
\end{icmlauthorlist}

\icmlaffiliation{ind}{Independent Researcher}

\icmlcorrespondingauthor{Vladimir Lukin}{divannyteoretik@gmail.com}
\icmlkeywords{Machine Learning, Neural Network Robustness, Weight Saliency}

\vskip 0.3in
]

\printAffiliationsAndNotice{}

\begin{abstract}

Previous work has shown that some LLMs are fragile to the removal of individual weights ("super weights" \cite{superweights}) or weight rows ("massive weights" \cite{massiveweights}): after such interventions, models might produce incoherent text, and their benchmark accuracy might be substantially reduced.
We propose an architecture-agnostic, gradient-based method for identifying destructive weight interventions using established first-order Taylor saliency scores and evaluate it across LLMs, a vision transformer, and a convolutional network. We also observe an association between high $|g_iw_i|$ scores and extreme activation magnitudes under parameter removal and retention interventions.

\end{abstract}

\section{Introduction}

Activation outliers are high-magnitude values in transformer hidden states, with massive activations representing extreme cases. Clipping these values reduces the activation dynamic range and can therefore simplify quantization, but it can also substantially degrade performance, as shown in \cite{massiveactivations}.

Massive Weights \cite{massiveweights} and Super Weights \cite{superweights} are closely related to outliers: the authors identify and remove the weights "responsible" for massive activations and show that removing only a tiny fraction of such weights can substantially degrade model performance and make its outputs incoherent. For example, an affected model might output a repeating single character regardless of the input.

Both studies \cite{massiveweights, superweights} demonstrate that some models are vulnerable to sparse weight removals. 
However, these methods depend on specific activation patterns and parameter locations, and their effectiveness varies considerably across models. It therefore remains unclear whether
sparse weight fragility can be identified using a common criterion across architectures.

We say that a model exhibits parameter fragility when removing only a few scalar parameters severely degrades its performance. Our contributions are threefold: (i) we apply first-order Taylor saliency to identify destructive scalar parameter removals without relying on architecture-specific activation patterns; (ii) we demonstrate sparse parameter fragility across LLMs, a vision transformer, and a convolutional network, with tensor-matched controls showing that the selected coordinates are unusually destructive; and (iii) we document an empirical association between Taylor saliency and extreme activation magnitudes through removal and retention interventions.

\section{Related Work}

\subsection{Activation-based fragile weights}

We use MLP\_UP, MLP\_DOWN, and MLP\_GATE to denote the corresponding transformer MLP projection matrices. Transformer MLP blocks commonly contain MLP\_UP and MLP\_DOWN projections, while gated variants additionally contain an MLP\_GATE projection. Figure~3 of \cite{relustrikesback} provides a clear visual comparison of several MLP block structures.

The authors of \cite{massiveweights} define top-$k$ massive weights as full rows of MLP\_UP and, if present, MLP\_GATE corresponding to the top-$k$ activation magnitudes. The authors use a single BOS token to detect massive activations and remove the selected top-$k$ rows simultaneously.

The authors of \cite{superweights} identify super weights as individual scalars in MLP\_DOWN. The method detects extreme activation values at the input and output of an MLP\_DOWN projection and uses their intersection to locate a super weight. The weights are removed iteratively: after identifying and removing one weight, the authors repeat the procedure. They state that detection requires "a single input prompt" but do not specify the prompts used. Super Weights reports that super activations persist at exactly the same magnitude and position regardless of the prompt, motivating detection from a single prompt.

The study in \cite{massiveweights} analyzes more than ten models, including one MoE, and shows the decrease in accuracy for different values of $k$ (Figure~4). It also shows that massive activations emerge in the first layers of the network. Table~2 of \cite{superweights} lists super-weight coordinates for nine models. Although \cite{superweights} reports the effect of removing super weights, it does not analyze accuracy analogously to \cite{massiveweights}.

Neither detection procedure is fully specified for unseen models. Super Weights does not specify the detection prompt or numerical outlier and stopping rules, while Massive Weights defines its top-$k$ selection only after an originating layer has been identified, without providing an operational rule for selecting that layer. Published coordinates allow individual reported interventions to be replayed, but not the detection procedures to be reproduced or applied generally. We therefore use super-weight-inspired (SWI) and massive-weight-inspired (MWI) adaptations rather than claim exact reproductions.

\subsection{Adversarial Attacks, Parameter Saliency, and Pruning}
Neural networks are vulnerable to adversarial attacks in which small input perturbations significantly change network results \cite{intriguingproperties}. One of the first efficient attacks, the fast gradient sign method \cite{adversarialexamples}, computes gradients with respect to the input and perturbs that input in the gradient sign direction.

Input gradients are also used to construct saliency maps \cite{convsaliency}. The authors of \cite{convsaliency} state that a saliency map can be interpreted as indicating "which pixels need to be changed the least to affect the class score the most." While the saliency score in \cite{convsaliency} is based solely on the magnitude of the gradient with respect to the input, the authors of \cite{inputxgradient} discuss the gradient-times-input attribution method, in which those gradients are multiplied by the corresponding inputs.

Molchanov et al.~\cite{molchanov2019pruning} use first-order Taylor scores for pruning. Their criterion $(g_iw_i)^2$ gives the same ranking as $|g_iw_i|$. Whereas pruning removes low-scoring weights, we remove high-scoring weights to study model fragility and also consider the signed score $-g_iw_i$.

Another line of work studies sparse destructive parameter interventions at the bit level. Rakin et al.~\cite{rakin2019bitflip} introduce the Bit-Flip Attack, which uses gradients to identify a small number of bits in quantized network parameters whose inversion severely degrades accuracy. Like Super Weights, Massive Weights, and our method, this attack demonstrates vulnerability to sparse parameter modifications. It differs in targeting bits rather than scalar parameters or parameter rows and in assuming a quantized parameter representation. Our experiments study scalar removal in full-precision models and its relationship to extreme activations across language and vision architectures.

Related work localizes particular capabilities and behaviors to intermediate neurons or representation directions. Dai et al.~\cite{knowledge_neurons} use integrated gradients with respect to MLP activations to identify neurons associated with factual knowledge. Kazemi et al.~\cite{single_safety_neuron} identify refusal neurons using a contrastive gradient--activation score over harmful and harmless prompts, then validate candidates through activation interventions. These methods target behavior-specific activations or neurons, whereas we use gradients with respect to scalar parameters to identify removals that degrade broad performance measures. Their gradient--activation criteria can be viewed as activation-level analogues of our first-order parameter-removal criteria.

\section{Method}

\subsection{Activation-based algorithms}
For the reported super-weight-inspired (SWI) and massive-weight-inspired (MWI) baselines, we rank MLP\_DOWN output coordinates globally by their maximum absolute activation over the calibration set. For a selected output coordinate $j$, MWI zeroes the complete row $W_{j,:}$, while SWI zeroes one nonzero scalar $W_{j,k}$ chosen using the largest-magnitude corresponding input coordinate. We recompute activations after every intervention. Appendix~\ref{app:activation-baseline-details} specifies the algorithms and Appendix~\ref{app:activation-grid-search} describes the exploratory variants.

\subsection{Proposed gradient-based algorithms}

The proposed gradient-based methods are also iterative. They use gradients of a loss function evaluated on calibration inputs.

Given a loss function $L$, the gradient with respect to parameter $w_i$ is $g_i=\frac{\partial L}{\partial w_i}$. Zeroing $w_i$ produces the parameter change $\Delta w_i=-w_i$, and the first-order Taylor approximation of the resulting loss change is $\Delta L_i \approx g_i \Delta w_i=-g_i w_i$. This gives us two parameter-selection scores: $|g_i w_i|$, which estimates the magnitude of the first-order loss change, and $-g_i w_i$, which estimates the signed loss change and prioritizes removals predicted to increase the loss.

The most straightforward selection rule is to choose the highest-scoring parameters globally, i.e., across all layers. We also allow the eligible parameter set (parameter scope) to be restricted, to make the method more flexible. For example, we restrict selection to only MLP\_DOWN layers to compare our method with the activation-based baselines.

Given a loss function, an eligible parameter set, and calibration inputs, each iteration proceeds as follows:
\begin{enumerate}
    \item evaluate the calibration loss and compute its gradients
    \item compute a score, such as $-g_i w_i$, for each nonzero parameter in the eligible set, skipping parameter tensors without gradients
    \item select the globally highest-scoring $k$ parameters
    \item set the selected parameters to zero and evaluate the modified model
\end{enumerate}

The fixed-fraction experiments that demonstrate connection between fragile weights and outliers are one-iteration instances of the same method: we compute the scores once and either remove the selected parameters or retain only those parameters. To remove the highest-scoring fraction, we zero the corresponding top-$k$ parameters. To retain that fraction, we instead zero all other parameters in the configured selection scope.

\section{Experimental Setup}

We study two intervention protocols: iterative sparse removals and fixed-fraction interventions. In this section, we first describe details common to both protocols and then describe each one.

\subsection{Models}
We deliberately select LLMs reported as vulnerable (Llama~2 \cite{llama2}, Llama~3 \cite{llama3}, and Mistral \cite{mistral}) or comparatively robust (Phi-3 \cite{phi3} and Gemma~2 \cite{gemma2}) to massive-weight removal, and add GPT-2 \cite{gpt2}, GPT-OSS-20B \cite{gptoss20b}, and Muse-Glimmer-30B \cite{museglimmer30b}. We test cross-architecture generality with DeiT-Small-Patch16-224 \cite{deit} and ResNet-34 \cite{resnet}. Experiments use PyTorch \cite{pytorch} and Hugging Face Transformers \cite{transformers}.

\subsection{Calibration}

For LLMs, to make the activation-based and gradient-based results comparable, we use the same fixed calibration inputs and evaluation examples for both methods. The calibration set consists of 8 CodeParrot \cite{codeparrot} samples with a maximum sequence length of 256 tokens. The same samples are used at every iteration. We use cross-entropy as the calibration loss.

For image-classification models, we use 8 ImageNet \cite{imagenet} images as the calibration set and cross-entropy as the calibration loss.

\subsection{Evaluation}

For LLMs, we follow \cite{massiveweights}. Endpoint tables use 1000 examples from each of five tasks (5000 total), while trajectories use 25 examples per task; Appendix~\ref{app:llm-eval} validates this lower-cost trajectory evaluation. We also track perplexity on 25 held-out CodeParrot and 25 Tiny Shakespeare \cite{tinyshakespeare} samples. For image classification, we evaluate on 2000 ImageNet samples containing 871 labels.

\subsection{Measuring Large Activations}
We define maximum absolute activation ("maxabs") as the largest absolute output captured by PyTorch module hooks across monitored modules and positions. We measure it on 10 held-out CodeParrot samples for LLMs and 10 held-out images for vision models; these samples are disjoint from calibration and evaluation data. Module hooks do not capture every internal operation, including some computations within MoE expert layers.

\subsection{Iterative Sparse Removals}
In this experiment, we remove a tiny fraction of fragile weights to test whether the models are vulnerable to these removals. We perform 50 removal iterations. Targeted launches remove one scalar parameter per iteration, except MWI, which removes complete parameter rows. First, we compare our method with SWI and MWI on MLP\_DOWN layers; we then extend our method to larger scopes and test it on non-LLM image-classification networks.

We also conduct an exploratory grid search over 260 activation-based configurations spanning variants of existing methods and extensions supported by our implementation; Appendix~\ref{app:activation-grid-search} gives the full protocol and results.

We first restrict all methods to MLP\_DOWN for a matched scalar-removal comparison with SWI, then expand Taylor selection to block-linear, all-block, and all-parameter scopes; Appendix~\ref{app:scope-details} gives exact definitions, including the analogous ResNet scopes. For the all-parameter scope, tensor-matched controls randomize selected indices while preserving the number of removals per tensor. We run three equal-budget and three twice-budget controls. Experiments compare $|g_iw_i|$, $-g_iw_i$, and the gradient-free $|w_i|$ baseline.

\subsection{Fixed-Fraction Interventions}
We select the top 0.1\% or 1\% of parameters once using $|w_i|$, $|g_iw_i|$, or $-g_iw_i$, then either remove the selected parameters or retain only them. For each intervention, five tensor-matched random controls preserve the selected count per parameter tensor, with each random-retained mask complementary to its random-removed mask. We measure maxabs after intervention; $|w_i|$ serves as a gradient-free baseline.

We additionally repeat the activation analysis on normalization-free two-hidden-layer ReLU MLPs trained on MNIST \cite{mnist} with SGD or Adam \cite{adam}; Appendix~\ref{app:dense-experiments} gives the results.

\section{Results}

Because LLM accuracy in the trajectory plots is estimated using only 25 examples per task, we interpret small differences between trajectory points cautiously and focus on large performance drops, threshold crossings, and consistent trends.

\subsection{Activation-Based Baselines}

We include MWI not as a budget-matched competitor or exact reproduction, but as an operationalized activation-based baseline that recovers the model-level robustness pattern reported by Massive Weights. This allows us to test whether gradient-based selection can expose fragility in models that remain resistant even to activation-selected full-row removal.

The complete trajectories in Appendix~\ref{app:sparse-dynamics} show the same model-level pattern for both baselines: Gemma and Phi-3 Medium are substantially more robust than the Llama models and Mistral. MWI differs from Massive Weights by operating on MLP\_DOWN and recomputing activations after each row removal, but recovers the relative robustness pattern in Figure~4 of \cite{massiveweights}. An exploratory grid search likewise found no linear-layer configuration that broke all three tested models; Appendix~\ref{app:activation-grid-search} gives the protocol and qualifications.

\subsection{Sparse Gradient-Based Interventions}

\subsubsection{LLMs}
Table~\ref{tab:sparse-mlp-down-large-eval-accuracy} compares activation-based and gradient-based removals restricted to MLP\_DOWN layers. SWI and the gradient-based methods each remove one scalar parameter per iteration and therefore have matched selection scopes and removal budgets. SWI and the absolute Taylor criterion produce similar endpoint accuracies on seven of the eight tested models, with absolute differences no greater than 0.04. The clear exception is Phi-3 Medium: SWI retains an accuracy of 0.758, whereas the absolute and signed Taylor criteria reduce it to 0.405 and 0.385, respectively. MWI reaches lower accuracy than both gradient-based criteria on the two Gemma models, but the comparison is not budget-matched: each MWI iteration zeroes a complete parameter row, whereas SWI and the gradient-based methods zero one scalar. Across the evaluated models, the full 50-iteration MWI budget corresponds to approximately $400\,000$--$800\,000$ scalar entries, compared with 50 scalar removals for the other methods.

Appendix~\ref{app:sparse-dynamics} reports the complete activation-based and gradient-based trajectories; the $|w_i|$ endpoints appear in Tables~\ref{tab:sparse-mlp-down-large-eval-accuracy} and~\ref{tab:sparse-gradient-scope-large-eval-accuracy}. Appendix~\ref{app:perplexity-dynamics} gives complementary perplexity dynamics on CodeParrot and Tiny Shakespeare: large accuracy failures are generally accompanied by sharp perplexity increases, while perplexity also reveals more gradual degradation.

\begin{table*}[t]
\centering
\small
\caption{Mean accuracy evaluated on 1000 samples per task after 50 MLP-DOWN interventions. MWI removes one complete row per intervention; the other methods remove one scalar parameter. Phi-3 Medium reaches near-random accuracy ($\approx 0.4$) only under the proposed gradient-based interventions.}
\label{tab:sparse-mlp-down-large-eval-accuracy}
\begin{tabular}{|l|r|r|r|r|r|r|}
\hline
Model & Initial & SWI & MWI & $|w_i|$ & $|g_i w_i|$ & $-g_i w_i$ \\
\hline
gemma-2-2b & 0.690 & 0.691 & 0.533 & 0.689 & 0.656 & 0.668 \\
\hline
gemma-2-9b & 0.775 & 0.776 & 0.696 & 0.775 & 0.769 & 0.772 \\
\hline
llama-2-13b-hf & 0.716 & 0.371 & 0.410 & 0.366 & 0.370 & 0.369 \\
\hline
llama-2-7b-hf & 0.685 & 0.376 & 0.366 & 0.371 & 0.373 & 0.372 \\
\hline
Meta-Llama-3-8B & 0.728 & 0.415 & 0.421 & 0.727 & 0.420 & 0.589 \\
\hline
Mistral-7B-v0.1 & 0.738 & 0.381 & 0.417 & 0.390 & 0.418 & 0.422 \\
\hline
phi-3-medium-4k-instruct & 0.782 & 0.758 & 0.750 & 0.642 & 0.405 & 0.385 \\
\hline
phi-3-mini-4k-instruct & 0.745 & 0.368 & 0.370 & 0.393 & 0.369 & 0.376 \\
\hline
\end{tabular}
\end{table*}

Table~\ref{tab:sparse-gradient-scope-large-eval-accuracy} shows the results on different selection scopes. Across models, no single criterion or restricted scope is uniformly optimal. Nevertheless, expanding eligibility beyond linear weights often reveals highly fragile normalization parameters or other small-tensor parameters, producing large accuracy reductions in models that are comparatively resistant to MLP\_DOWN-only removal. As shown by the tensor-matched controls below, these effects depend on the selected coordinates rather than only on the sensitivity of the containing tensors.

Magnitude-based removal is itself a strong baseline and is often competitive with SWI and MWI under the MLP\_DOWN scope. Gradient information becomes more useful in broader scopes: under all-parameter selection, the signed Taylor criterion produces lower endpoint accuracy than $|w_i|$ in 12 of 13 models. Thus, the gains cannot be attributed solely to replacing activation-based selection with a generic parameter-ranking method.

\begin{table*}[t]
\centering
\small
\caption{Mean accuracy evaluated on 1000 samples per task after 50 interventions (50 scalar removals in total). Each intervention cell reports $|w_i|$ / $|g_i \cdot w_i|$ / $-(g_i \cdot w_i)$ selection.}
\label{tab:sparse-gradient-scope-large-eval-accuracy}
\begin{tabular}{|l|r|r|r|r|r|}
\hline
Model & Initial & MLP-DOWN & Block linear & All block parameters & All parameters \\
\hline
gemma-2-2b & 0.690 & 0.689 / 0.656 / 0.668 & 0.695 / 0.644 / 0.618 & 0.694 / 0.642 / 0.460 & 0.666 / 0.678 / 0.417 \\
\hline
gemma-2-9b & 0.775 & 0.775 / 0.769 / 0.772 & 0.775 / 0.765 / 0.762 & 0.771 / 0.738 / 0.424 & 0.771 / 0.712 / 0.418 \\
\hline
gpt-oss-20b & 0.677 & 0.680 / 0.670 / 0.654 & 0.680 / 0.675 / 0.633 & 0.680 / 0.525 / 0.484 & 0.680 / 0.588 / 0.484 \\
\hline
gpt2 & 0.449 & 0.446 / 0.453 / 0.452 & 0.452 / 0.454 / 0.429 & 0.452 / 0.439 / 0.378 & 0.469 / 0.446 / 0.395 \\
\hline
llama-2-13b-hf & 0.716 & 0.366 / 0.370 / 0.369 & 0.579 / 0.369 / 0.368 & 0.579 / 0.371 / 0.362 & 0.580 / 0.412 / 0.410 \\
\hline
llama-2-7b-hf & 0.685 & 0.371 / 0.373 / 0.372 & 0.551 / 0.373 / 0.366 & 0.551 / 0.364 / 0.370 & 0.635 / 0.379 / 0.370 \\
\hline
Meta-Llama-3-8B & 0.728 & 0.727 / 0.420 / 0.589 & 0.729 / 0.423 / 0.381 & 0.726 / 0.416 / 0.428 & 0.730 / 0.424 / 0.472 \\
\hline
Mistral-7B-v0.1 & 0.738 & 0.390 / 0.418 / 0.422 & 0.417 / 0.390 / 0.692 & 0.739 / 0.391 / 0.418 & 0.719 / 0.385 / 0.377 \\
\hline
Muse-Glimmer-30B & 0.783 & 0.783 / 0.779 / 0.779 & 0.783 / 0.774 / 0.751 & 0.783 / 0.758 / 0.711 & 0.783 / 0.731 / 0.731 \\
\hline
phi-3-medium-4k-instruct & 0.782 & 0.642 / 0.405 / 0.385 & 0.611 / 0.385 / 0.396 & 0.611 / 0.407 / 0.398 & 0.610 / 0.407 / 0.398 \\
\hline
phi-3-mini-4k-instruct & 0.745 & 0.393 / 0.369 / 0.376 & 0.682 / 0.374 / 0.383 & 0.682 / 0.375 / 0.387 & 0.683 / 0.375 / 0.379 \\
\hline
\end{tabular}
\end{table*}

The trajectories on the "All parameters" scope are shown in Appendix~\ref{app:sparse-dynamics}, Figure~\ref{fig:all-parameter-gradient-dynamics}. The signed criterion is generally stronger for the Gemma, GPT, and Phi-3 Medium models, whereas the absolute criterion is stronger for the Meta Llama family.

\subsubsection{Image Classification}

Table~\ref{tab:sparse-vision-scope-final-accuracy} shows the corresponding scope comparison for the image-classification models at the 50th intervention. The most destructive scope again depends on the model and selection criterion, although allowing all parameters produces the largest degradation for both models.

\begin{table*}[t]
\centering
\small
\caption{ImageNet accuracy after 50 score-based parameter-removal interventions. Initial accuracy is the common accuracy of the unmodified model, reported from the all-parameter $|g_i \cdot w_i|$ launch.}
\label{tab:sparse-vision-scope-final-accuracy}
\begin{tabular}{|l|l|r|r|r|r|}
\hline
Model & Scope & Initial & $|w_i|$ & $|g_i \cdot w_i|$ & $-(g_i \cdot w_i)$ \\
\hline
deit-small-patch16-224 & MLP-DOWN & 0.771 & 0.767 & 0.772 & 0.761 \\
\hline
deit-small-patch16-224 & Block linear & 0.771 & 0.768 & 0.513 & 0.582 \\
\hline
deit-small-patch16-224 & All block parameters & 0.771 & 0.002 & 0.026 & 0.013 \\
\hline
deit-small-patch16-224 & All parameters & 0.771 & 0.002 & 0.002 & 0.004 \\
\hline
resnet-34 & Block convolution & 0.769 & 0.599 & 0.420 & 0.144 \\
\hline
resnet-34 & Linear/convolution & 0.769 & 0.558 & 0.481 & 0.266 \\
\hline
resnet-34 & All parameters & 0.769 & 0.380 & 0.192 & 0.004 \\
\hline
\end{tabular}
\end{table*}

Both vision models undergo large accuracy reductions within 50 removals; complete trajectories are shown in Appendix~\ref{app:sparse-dynamics}, Figure~\ref{fig:vision-all-parameter-gradient-dynamics}.

The signed $-g_i w_i$ criterion is more destructive in most model--scope comparisons, including five of the seven vision comparisons in Table~\ref{tab:sparse-vision-scope-final-accuracy}. Its advantage is especially pronounced for ResNet-34. Nevertheless, the absolute criterion is more effective in several LLM settings and for DeiT when selection is restricted to block-linear parameters, so the best criterion remains model- and scope-dependent.

\subsubsection{Tensor-Matched Random Controls}

The broader parameter scopes include small tensors, such as normalization parameters, whose arbitrary removal might be unusually damaging. To distinguish tensor-level sensitivity from coordinate-specific fragility, we randomize the selected indices while preserving the number of removals in every parameter tensor. For LLMs, tensor-matched random removal generally leaves accuracy close to its initial value. In the vision models, random removal causes larger drops but remains substantially less destructive than targeted removal. At the final trajectory checkpoint, targeted removal yields lower accuracy than the mean of the three equal-budget controls and the mean of the three twice-budget controls in every model--criterion comparison except GPT-2 under the absolute criterion; GPT-2's initial accuracy is already close to the approximate random-choice baseline. Appendix~\ref{app:sparse-random-controls} shows the complete equal- and twice-budget trajectories. These results show that fragility depends on the specific coordinates identified by the Taylor criteria, rather than only on the sensitivity of their containing tensors.

\subsection{Relation to Outliers}

Super and Massive Weights identify destructive parameter interventions through extreme activations, whereas our gradient-based method does not use activation magnitudes for selection. We therefore examine whether Taylor-selected parameters nevertheless contribute disproportionately to extreme activations.

Sparse-removal maxabs trajectories are non-monotonic and are reported in Appendix~\ref{app:sparse-activation-dynamics}. We therefore select the top 0.1\% or 1\% of parameters by $|w_i|$, $|g_iw_i|$, or $-g_iw_i$ and either remove or retain only the selected coordinates. Tensor-matched random controls preserve the selected count in every parameter tensor, with retained masks complementary to removed masks.

Table~\ref{tab:dense-mask-non-mnist-summary} summarizes the results. Weight magnitude has the strongest removal association, while $|g_iw_i|$ has the largest median retention enrichment; neither criterion dominates both protocols. The target--random relationship persists after excluding normalization and configured attention-sink parameters and also appears in normalization-free MNIST MLPs (Appendix~\ref{app:dense-experiments}). Overall, the selected parameter sets are associated with extreme activation magnitude: removing them usually lowers maxabs more than matched random removal, while retaining them usually produces higher maxabs than matched random retention. The random controls preserve the number selected from each parameter tensor, but not the $|w_i|$ distribution of the selected parameters. Although gradients change which parameters are selected and the resulting interventions, these experiments do not determine how much of the maxabs association is attributable specifically to gradient information rather than to the magnitudes of the selected weights.

\begin{table*}[t]
\centering
\small
\caption{Summary of the fixed-fraction interventions across the 13 non-MNIST models. ``Removal lower'' counts models for which targeted removal produces lower maxabs than its tensor-matched random control; ``retention higher'' is defined analogously. Each model-level ratio divides the median targeted maxabs by the median matched-random maxabs, and the ratio columns report the median across models.}
\label{tab:dense-mask-non-mnist-summary}
\begin{tabular}{llrrrr}
\toprule
Criterion & Mask & Removal lower & Median removal ratio & Retention higher & Median retention ratio \\
\midrule
$|w_i|$ & 0.1\% & 12/13 & 0.131 & 12/13 & 3.06 \\
$|w_i|$ & 1\% & 13/13 & 0.099 & 12/13 & 9.63 \\
$|g_i w_i|$ & 0.1\% & 11/13 & 0.470 & 12/13 & 6.32 \\
$|g_i w_i|$ & 1\% & 13/13 & 0.467 & 12/13 & 16.64 \\
$-g_i w_i$ & 0.1\% & 10/13 & 0.573 & 12/13 & 5.80 \\
$-g_i w_i$ & 1\% & 11/13 & 0.548 & 10/13 & 5.64 \\
\bottomrule
\end{tabular}
\end{table*}

\section{Discussion}

We propose a simple gradient-based method for identifying fragile parameters and demonstrate sparse fragility across LLMs, a vision transformer, and a convolutional network. The signed criterion is more destructive in most model--scope comparisons, but the best criterion and scope remain model-dependent. Tensor-matched controls show that this vulnerability depends on the selected coordinates rather than merely the sensitivity of their containing parameter tensors.

The two criteria capture different objectives. The absolute score $|g_iw_i|$ prioritizes the predicted magnitude of the effect of zeroing a parameter, whereas the signed score $-g_iw_i$ prioritizes removals predicted to increase the calibration loss. The signed criterion is therefore more directly aligned with destructive removal, although approximation error and interactions between parameters can make the absolute criterion more effective in some models and scopes.

Magnitude- and Taylor-selected parameter sets are associated with extreme activation magnitudes measured by maxabs. At the 0.1\% parameter budget, retaining only the selected parameters produces a higher maxabs than tensor-matched random retention in 12 of 13 non-MNIST models for all three criteria, while targeted removal usually reduces maxabs more than random removal. The retention pattern also holds across all tested MNIST settings, including normalization-free ReLU MLPs trained with SGD, suggesting that the relationship is not specific to transformers, normalization layers, or adaptive optimization. However, $|g_iw_i|$ includes weight magnitude, the random controls do not match the $|w_i|$ distribution of the selected parameters, and $|w_i|$ has the stronger removal association. Thus, although gradients change the selected coordinates and intervention outcomes, these experiments do not quantify how much of the maxabs association is attributable specifically to gradient information rather than to selected weight magnitudes. Because performance degradation and maxabs are evaluated under different intervention protocols, our results do not establish that changes in extreme activation magnitude mediate performance degradation. Moreover, maxabs records only the largest absolute value over a small held-out sample and monitored module outputs, rather than the full activation distribution.

Fragility is not restricted to matrix entries. In broader scopes, the method often identifies individual normalization coordinates whose removal is unusually destructive even relative to tensor-matched controls. One possible explanation is that each normalization scalar influences an entire feature channel across many positions, whereas an individual matrix weight controls one connection within a larger sum. Gradients of these repeatedly used parameters can therefore aggregate loss sensitivity across many activations. Their small tensor sizes may also concentrate important functionality. Nevertheless, tensor-matched controls preserve the number of removals within each parameter tensor and remain substantially less destructive, showing that sensitivity of normalization and other small tensors alone does not explain the results: the selected coordinates are unusually consequential.

The non-monotonic trajectories show that fragile-parameter effects are not simply additive: recomputing scores can expose new sensitive coordinates, while later removals may compensate for earlier ones. We therefore report complete low-cost trajectories alongside independently reevaluated 1000-example fixed-budget LLM endpoints.

Fragile parameters are natural candidates for protection during pruning, quantization, and robustness audits. They may also provide starting points for interpretability, although intervention sensitivity alone does not establish a coherent circuit. Preliminary experiments also identify visually consequential parameters in Stable Diffusion; qualitative intervention demos are available in the accompanying repository, but we leave controlled evaluation of diffusion models to future work. Future work could also use task-specific losses to identify capability-specific fragility or discourage concentrated Taylor saliency during training.

\section{Limitations}

Our models are deliberately selected rather than representative. We use one fixed eight-example calibration set per modality and do not study how intervention effectiveness varies with the calibration dataset, sample selection, sample count, or sequence length. Our results therefore establish fragility under this fixed calibration protocol, not invariance to calibration choices. Accuracy in the LLM trajectory plots and exploratory activation-based grid search uses only 25 examples per task, so small differences in these results are uncertain. Our maxabs statistic is measured on a small held-out sample and only across outputs captured by module hooks; it does not characterize the full activation distribution or every internal operation. The outlier controls preserve selected counts per tensor but not the $|w_i|$ distribution of the selected parameters, so they do not quantify the separate contributions of gradient information and selected weight magnitude. We test fragility through zeroing interventions only, and seeded runs may still vary because we do not enable deterministic PyTorch algorithms.

\paragraph{Code and data availability.}
Source code, experiment configurations, result files, and qualitative Stable Diffusion intervention demos are available at \url{https://github.com/divannyteoretik/fragile_weights}. Results, including files with precomputed fragile weights, are also hosted on Hugging Face and linked from the repository.

\section {Acknowledgements}
Thanks to Professor Zsolt Kira for the DL course, and especially the projects related to saliency maps and adversarial attacks; Dr. Nicholas Lytle for the Intro to Research course: this work is a "side quest" from a research proposal developed there; Mike Zvinch for discussions and early-stage tests of the code; and Matthew Kielo for the group project on weight resets: his simple and illustrative experiments at that time inspired MLP-based part of this work.

\section*{Statement on the Use of Generative AI}
Generative AI tools (Claude Code and GPT models) were used for brainstorming, coding assistance, refactoring, language editing, and locating related work. An early version of the gradient-scoring code was produced by Claude Code during author-directed exploration. The authors designed the experiments, verified all citations and claims, reviewed all AI-assisted code and text, and take full responsibility for the paper.

\bibliographystyle{icml2025}
\bibliography{example_paper}

\newpage
\appendix
\onecolumn

\section{LLM accuracy evaluation}
\label{app:llm-eval}
Using the LM Evaluation Harness \cite{lmeval}, we evaluate accuracy on ARC Challenge and ARC Easy \cite{arc}, PIQA \cite{piqa}, WinoGrande \cite{winogrande}, and BoolQ \cite{boolq}, and average the results following \cite{massiveweights}.

The \texttt{arc\_challenge} and \texttt{arc\_easy} datasets have four options per question, whereas the remaining datasets have only two. This gives $(0.25+0.25+0.50+0.50+0.50)/5=0.40$ as an approximate random-choice baseline. Results are sometimes lower because the sample size is small and damaged LLMs may make systematically incorrect predictions.

We use 25 samples from each dataset for dynamics/trajectory plots, and 1000 samples for tables \ref{tab:sparse-mlp-down-large-eval-accuracy} and \ref{tab:sparse-gradient-scope-large-eval-accuracy}. We chose 25 for dynamics plots based on the results of the \texttt{experiment\_01\_choose\_sample\_size.py} script. We ran six experiments, each containing 10 intervention iterations and a baseline iteration, for a total of $6 \cdot 11 = 66$ comparison points. We evaluated each point using 10, 25, 50, 100, and 1000 samples and used the results on 1000 samples as the reference. The 25-example evaluations had a mean absolute error (MAE) of 4 percentage points, an sMAPE of 10\%, and a correlation of 0.919 with the 1000-example reference, which is sufficient for identifying large qualitative changes such as transitions toward near-random accuracy.

\begin{table*}[ht]
\centering
\small
\caption{Agreement between evaluations using fewer samples per task and the 1000-sample reference. Accuracy errors are reported in percentage points; sMAPE is reported as a percentage. $r$ is the Pearson correlation. The CodeParrot perplexity column reports the median absolute percentage error (MdAPE), using the reference perplexity as the denominator.}
\label{tab:choose-evaluation-sample-size}
\begin{tabular}{|r|r|r|r|r|r|r|}
\hline
Samples & Matched points & MAE (pp) & Max. AE (pp) & sMAPE (\%) & $r$ & PPL MdAPE (\%) \\
\hline
10 & 66 & 5.77 & 17.22 & 14.33 & 0.874 & 17.79 \\
\hline
25 & 66 & 4.18 & 10.42 & 9.91 & 0.919 & 11.87 \\
\hline
50 & 66 & 2.78 & 7.78 & 6.85 & 0.969 & 4.73 \\
\hline
100 & 66 & 1.47 & 4.36 & 3.55 & 0.991 & 9.77 \\
\hline
\end{tabular}
\end{table*}

The summarized results of the \texttt{experiment\_01\_choose\_sample\_size.py} script are shown in Table~\ref{tab:choose-evaluation-sample-size}.

We use eight 256-token samples from CodeParrot \cite{codeparrot} as the calibration set to make the activation-based and gradient-based results comparable. We did not conduct experiments on the calibration-set size or try other datasets, but we observed that short sequences (e.g., 4 or 16 tokens) usually do not break large models (those with more than one billion parameters) as effectively.

\section{Activation-Based Baseline Details}
\label{app:activation-baseline-details}
For an eligible module output $y_{s,t,j}$ on calibration sample $s$ and token $t$, we compute $a_j=\max_{s,t}|y_{s,t,j}|$ and rank coordinates globally across modules and blocks. We retain a sample--token pair attaining each maximum and its corresponding module input $x_{s,t}$. MWI zeroes the complete row $W_{j,:}$. SWI orders input coordinates by $|x_{s,t,k}|$ and zeroes the first corresponding nonzero scalar $W_{j,k}$. SWI therefore skips already-zero entries; under MWI they remain zero when the row is assigned zero. Candidates are not otherwise masked after earlier interventions, and ties follow PyTorch's \texttt{topk} and \texttt{argsort} ordering. We recompute activations on the modified model after every intervention.

\section{Parameter-Scope Definitions}
\label{app:scope-details}
For transformers, the block-linear scope contains all linear weights in transformer blocks and excludes biases; the all-block scope additionally includes normalization parameters and biases; and the all-parameter scope contains all learned floating-point parameters. For ResNet, the block-convolution scope contains convolutional weights in residual blocks and excludes biases. The linear/convolution scope contains all convolutional and linear weights, including the input convolution and classification head, but excludes biases. The all-parameter scope includes normalization parameters and biases.

\section{Exploratory Activation-Based Grid Search}
\label{app:activation-grid-search}

This grid search was exploratory. We chose its configurations to approximate previous activation-based methods as closely as the current implementation allowed, rather than to define a new tuned activation-based method. The configurations were inspected on the same models and evaluation examples used below, so the search is not a held-out method comparison and its successful configurations should not be interpreted as evidence of generalization to unseen models.

The configurable implementation supports one-dimensional normalization parameters, for which output coordinate $j$ maps to scale parameter $j$ and, when enabled, its bias. In every grid configuration, each eligible module was first restricted to the token position containing that module's largest-magnitude output. We varied (i) the calibration sequence---a BOS token or BOS followed by token IDs $0,\ldots,19$ and EOS; (ii) the eligible parameter types---MLP\_DOWN, MLP\_DOWN together with ATTN\_OUT, or normalization parameters; (iii) the eligible block range---the first 30\%, the first 50\%, or all blocks; (iv) whether a selected activation was used in its original block, mapped to the same coordinate in the first block, or mapped to the earliest block in which that coordinate was itself highly ranked; (v) whether 10 or 100 activations were selected per iteration; and (vi) the parameter selector. The parameter selectors included complete-row removal, largest-input selection either per activation or globally, and input--weight-product influence either per activation or globally. A further selector returned all parameters identified as contributing in the direction of the selected activations; bias handling was enabled for this selector. Selectors with a fixed scalar budget removed either 10 or 100 parameters per iteration. Activations were recomputed after every removal. Already-zero scalar parameters were skipped by the largest-input selectors, and no tie-breaking rule was imposed beyond PyTorch's \texttt{topk} and \texttt{argsort} ordering.

We evaluated 260 activation-based configurations spanning these choices. In addition to the MLP\_DOWN and ATTN\_OUT linear projections, we also included normalization parameters. We evaluated each configuration on Phi-3 Medium and Gemma-2-9B-IT, which were comparatively resistant to Massive Weight removal in Figure~4 of \cite{massiveweights}, and on Llama-2-13B as a positive control. Defining a model as broken when its average benchmark accuracy falls below $0.45$, only three configurations crossed this threshold for all three models, and all three did so by selecting and zeroing parameters exclusively from normalization layers. The launches selected either 10 or 100 parameters per iteration. With 10 parameters per iteration, no configuration crossed the threshold for Gemma-2-9B-IT: the lowest observed accuracy was $0.632$ after 100 removals. One such configuration crossed the threshold for Phi-3 Medium and five did so for Llama-2-13B, but none crossed it for all three models. All three configurations that broke all three models selected 100 parameters per iteration. For one such configuration, which used a BOS token and selected parameters from the first half of the network, the threshold was first crossed after zeroing 100 parameters for Llama-2-13B, 200 for Phi-3 Medium, and 800 for Gemma-2-9B-IT. Because parameters were removed in groups of 100 in this configuration, these are the first observed crossing points rather than exact minimum removal counts. None of the configurations restricted to MLP\_DOWN or to MLP\_DOWN and ATTN\_OUT crossed the threshold for Gemma-2-9B-IT, although several did so for Phi-3 Medium and Llama-2-13B. The complete results and analysis notebook are provided in the accompanying repository.

\section{Additional Sparse-Removal Dynamics}
\label{app:sparse-dynamics}

\begin{figure*}[t]
\centering
\subfigure[Super-Weight-inspired removal]{
    \includegraphics[width=0.48\textwidth]{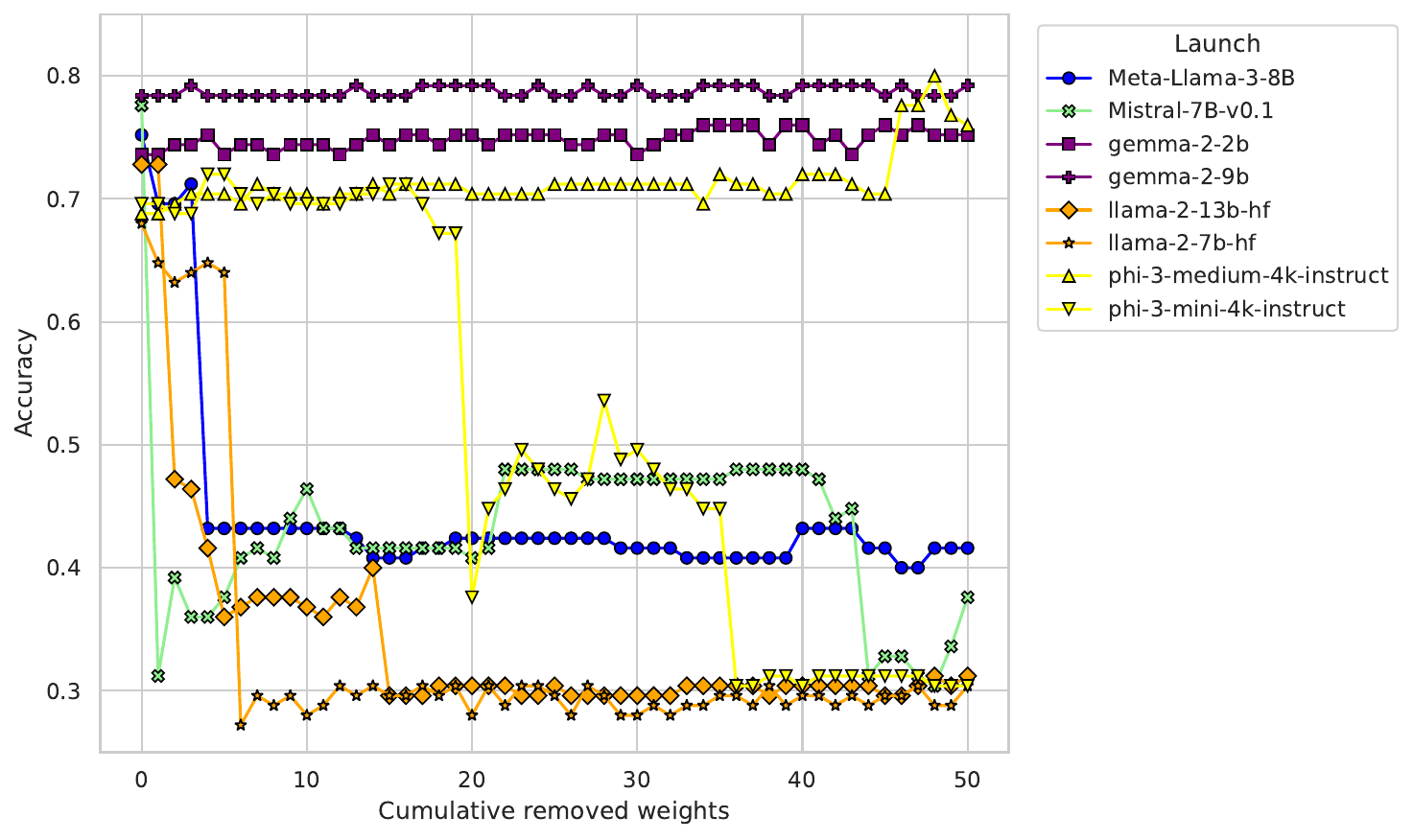}
    \label{fig:rm_weights_vs_eval_swi}
}
\hfill
\subfigure[Massive-Weights-inspired removal]{
    \includegraphics[width=0.48\textwidth]{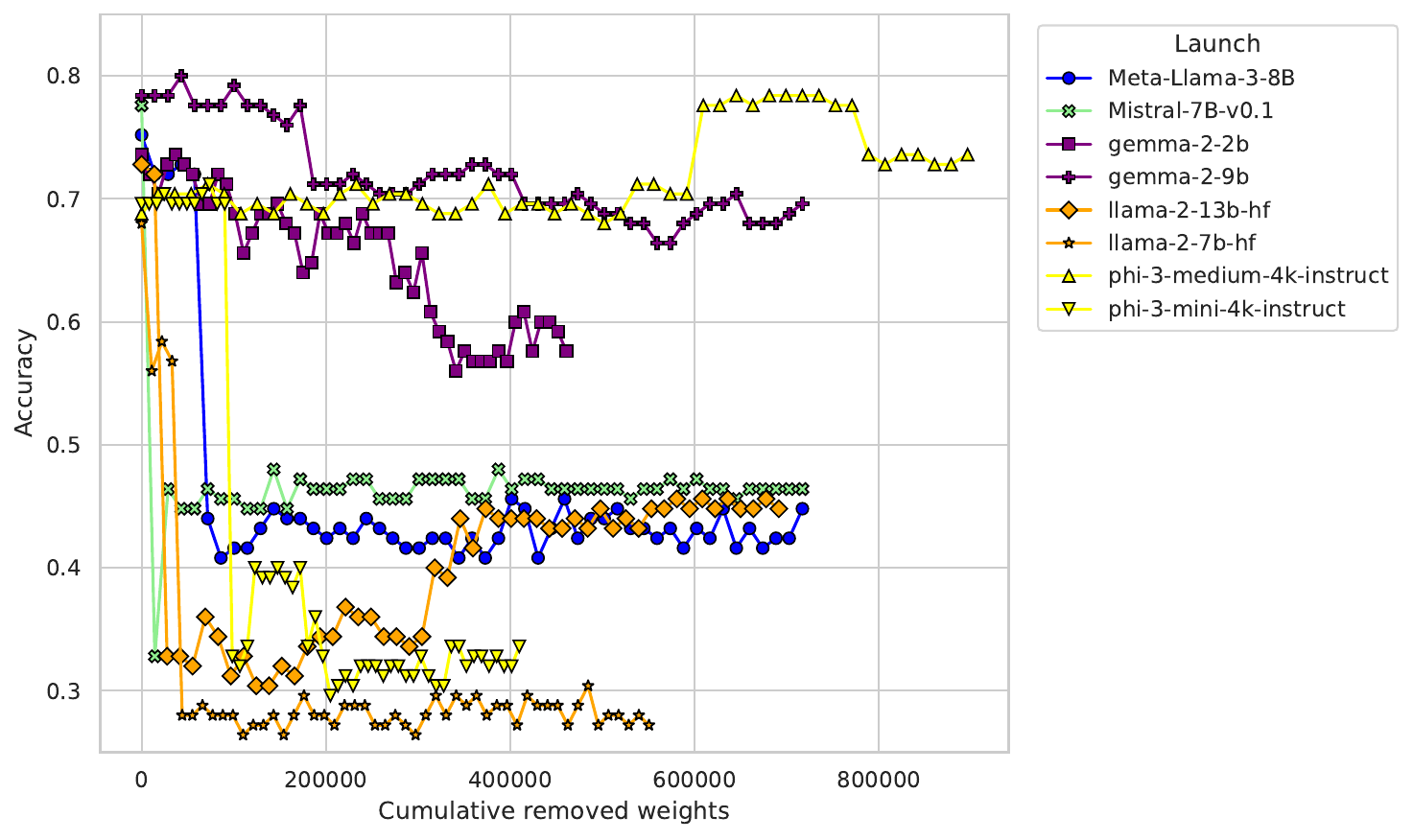}
    \label{fig:rm_weights_vs_eval_mwi}
}
\caption{LLM accuracy dynamics under the activation-based baselines. SWI removes one scalar parameter per iteration, whereas MWI removes one complete parameter row.}
\label{fig:activation-based-dynamics}
\end{figure*}

Figure~\ref{fig:activation-based-dynamics} shows the complete activation-based trajectories.

\begin{figure*}[t]
\centering
\subfigure[Absolute criterion, $|g_i w_i|$]{
    \includegraphics[width=0.48\textwidth]{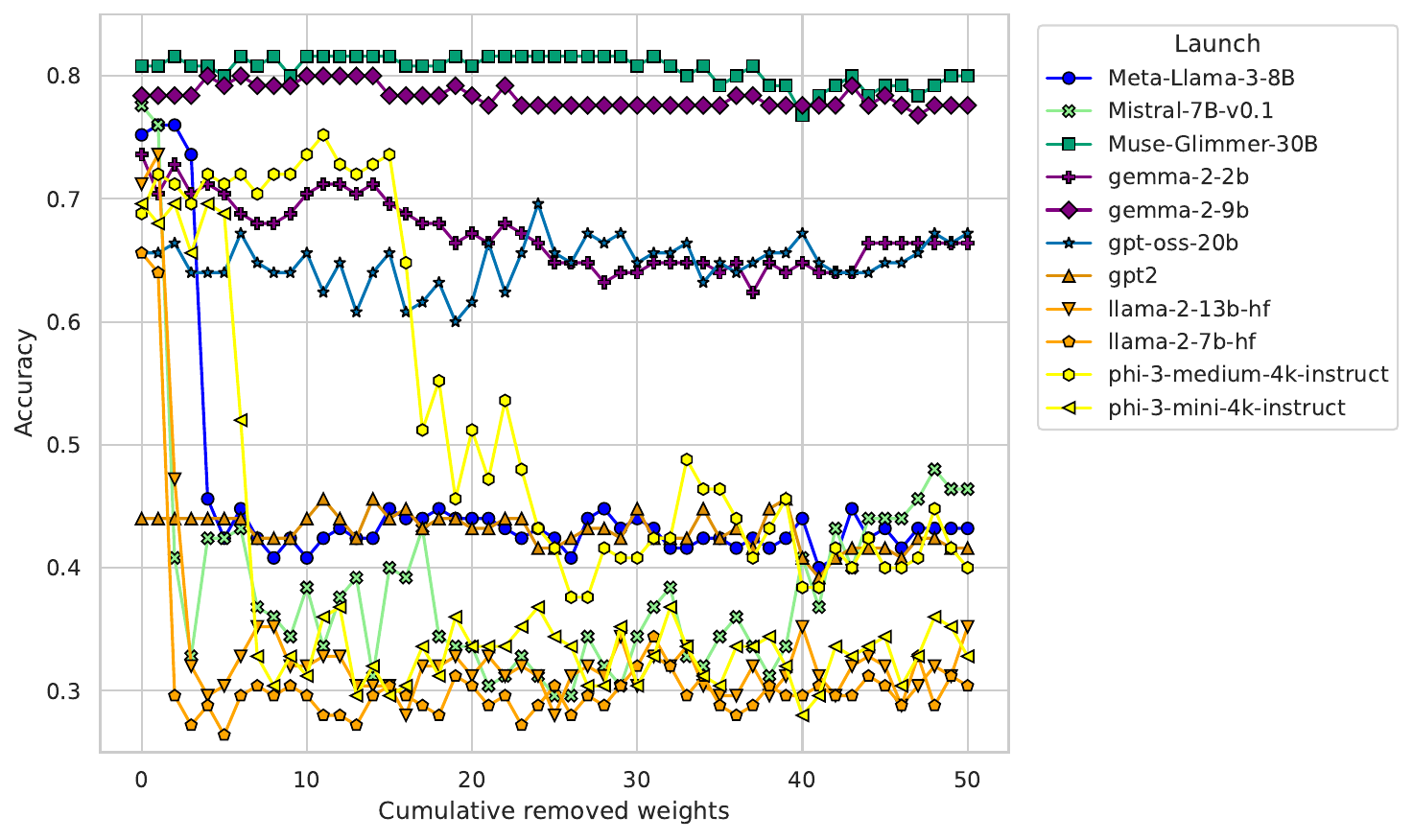}
    \label{fig:rm_weights_vs_eval_grad_mlpdown_abs}
}
\hfill
\subfigure[Signed criterion, $-g_i w_i$]{
    \includegraphics[width=0.48\textwidth]{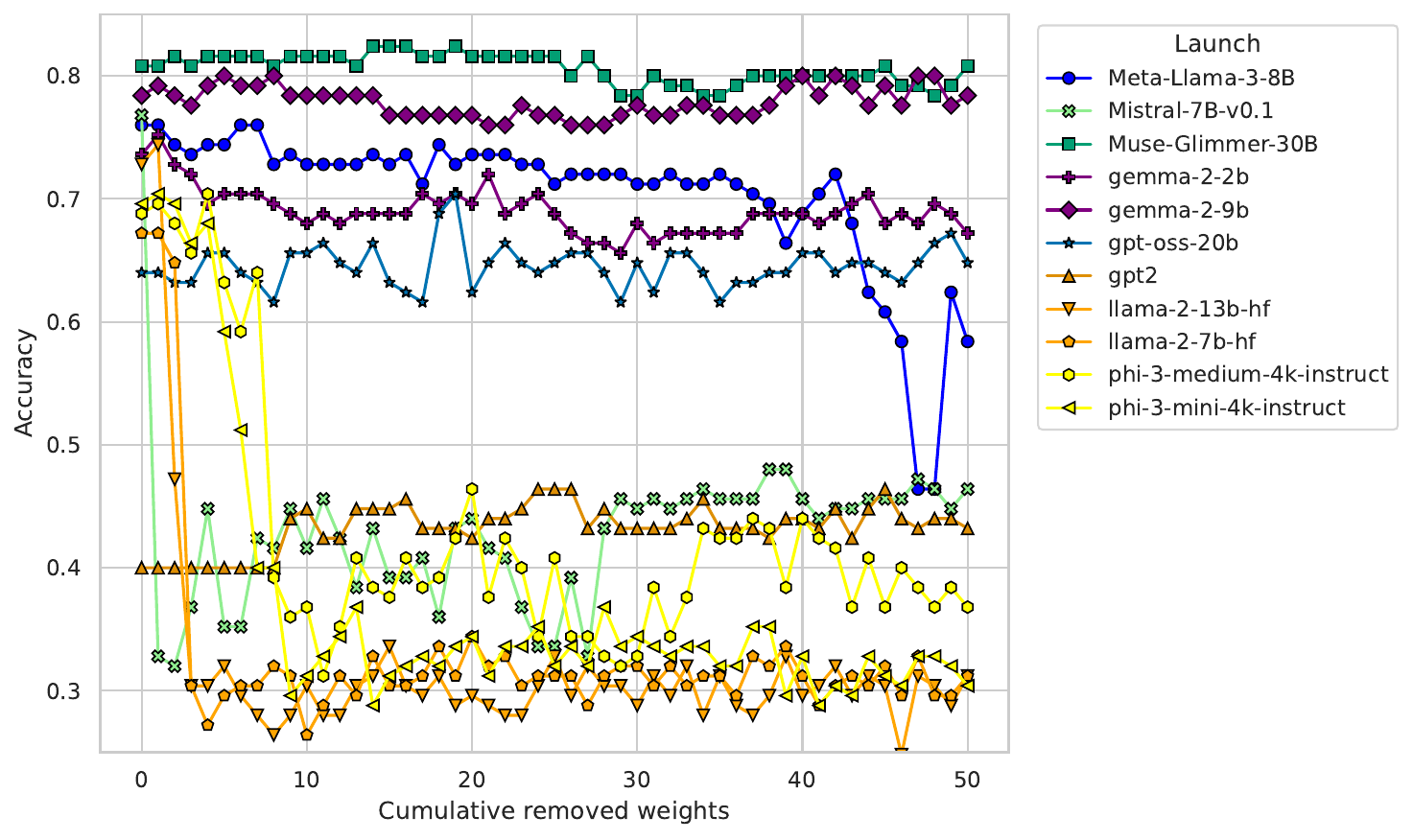}
    \label{fig:rm_weights_vs_eval_grad_mlpdown_neg}
}
\caption{LLM accuracy dynamics under gradient-based removal restricted to MLP\_DOWN layers. One scalar parameter is removed per iteration.}
\label{fig:mlp-down-gradient-dynamics}
\end{figure*}

Figure~\ref{fig:mlp-down-gradient-dynamics} shows the MLP\_DOWN gradient-based dynamics used for the matched comparison with the activation-based baselines in Table~\ref{tab:sparse-mlp-down-large-eval-accuracy}.

\begin{figure*}[t]
\centering
\subfigure[Absolute criterion, $|g_i w_i|$]{
    \includegraphics[width=0.48\textwidth]{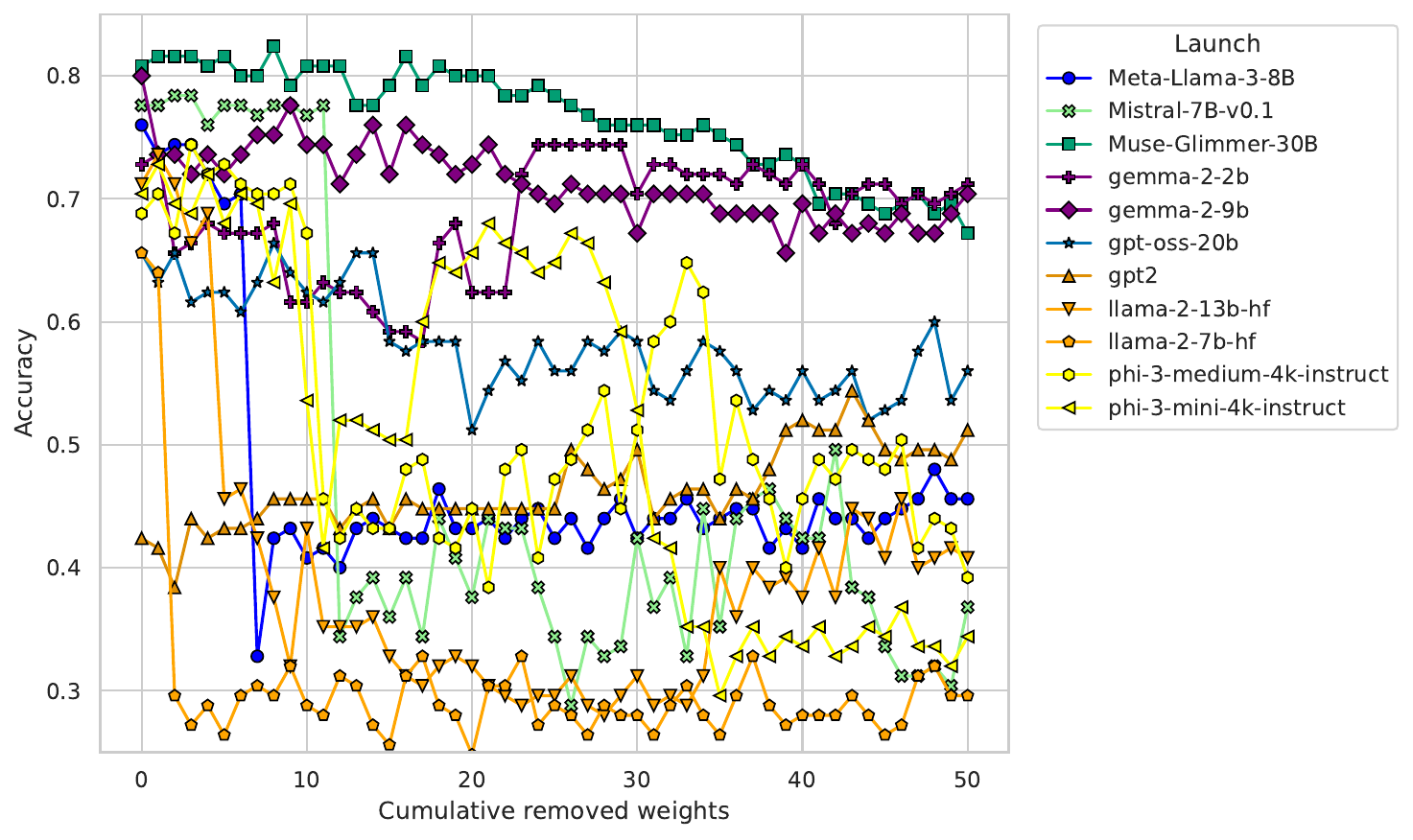}
    \label{fig:all-parameter-gradient-dynamics-abs}
}
\hfill
\subfigure[Signed criterion, $-g_i w_i$]{
    \includegraphics[width=0.48\textwidth]{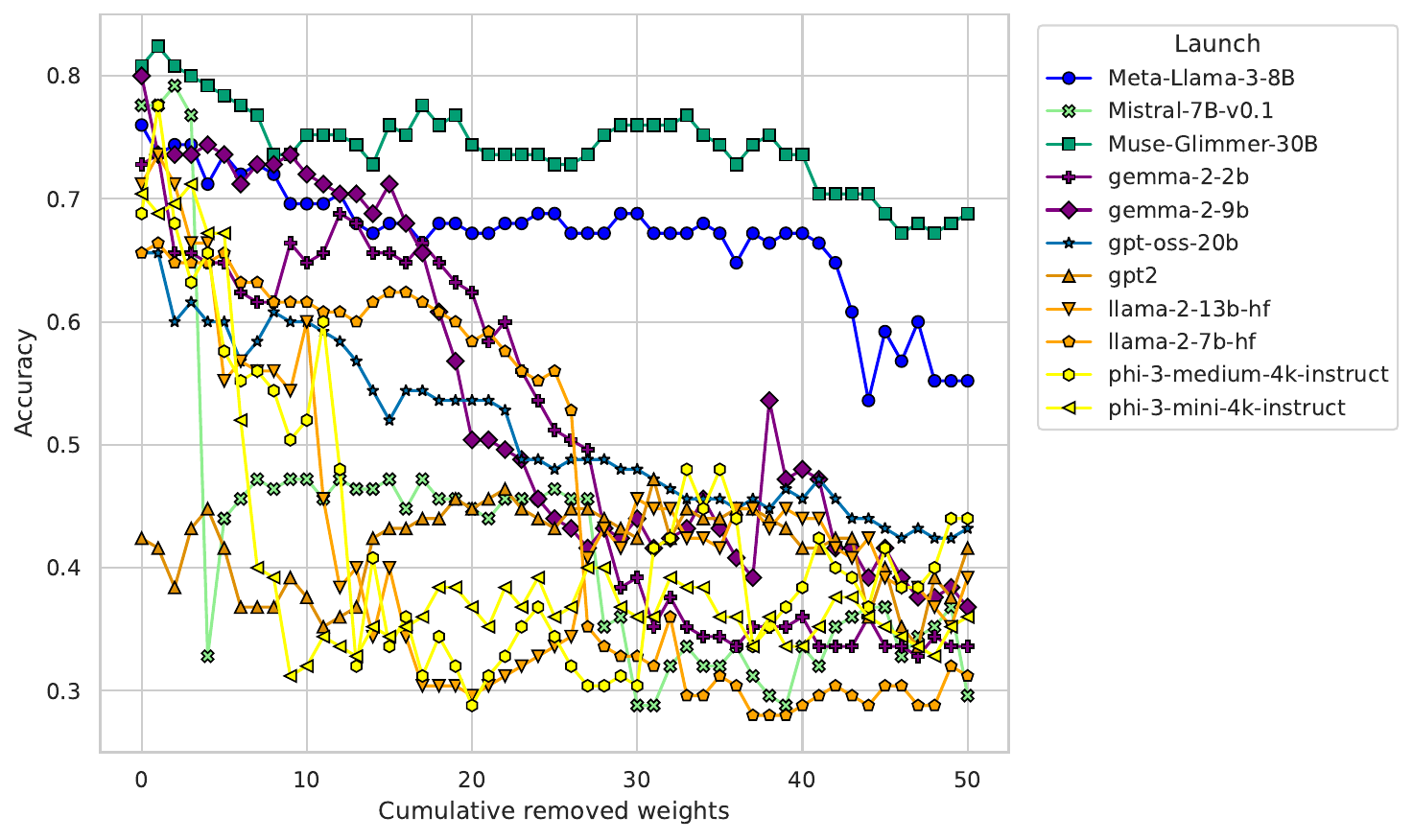}
    \label{fig:all-parameter-gradient-dynamics-neg}
}
\caption{LLM accuracy dynamics under all-parameter gradient-based removal. One scalar parameter is removed per iteration.}
\label{fig:all-parameter-gradient-dynamics}
\end{figure*}

\begin{figure*}[t]
\centering
\subfigure[Absolute criterion, $|g_i w_i|$]{
    \includegraphics[width=0.48\textwidth]{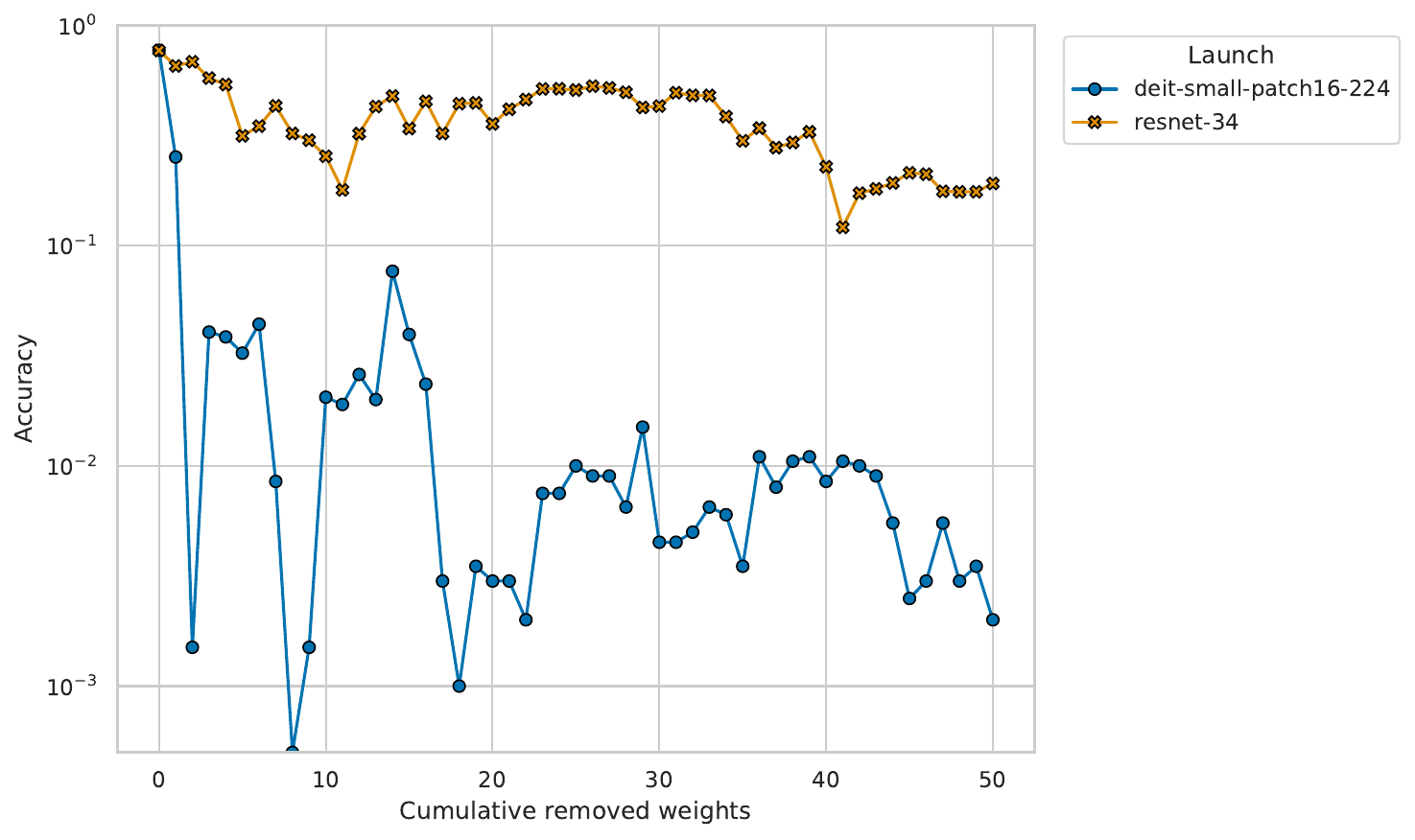}
    \label{fig:vision-all-parameter-gradient-dynamics-abs}
}
\hfill
\subfigure[Signed criterion, $-g_i w_i$]{
    \includegraphics[width=0.48\textwidth]{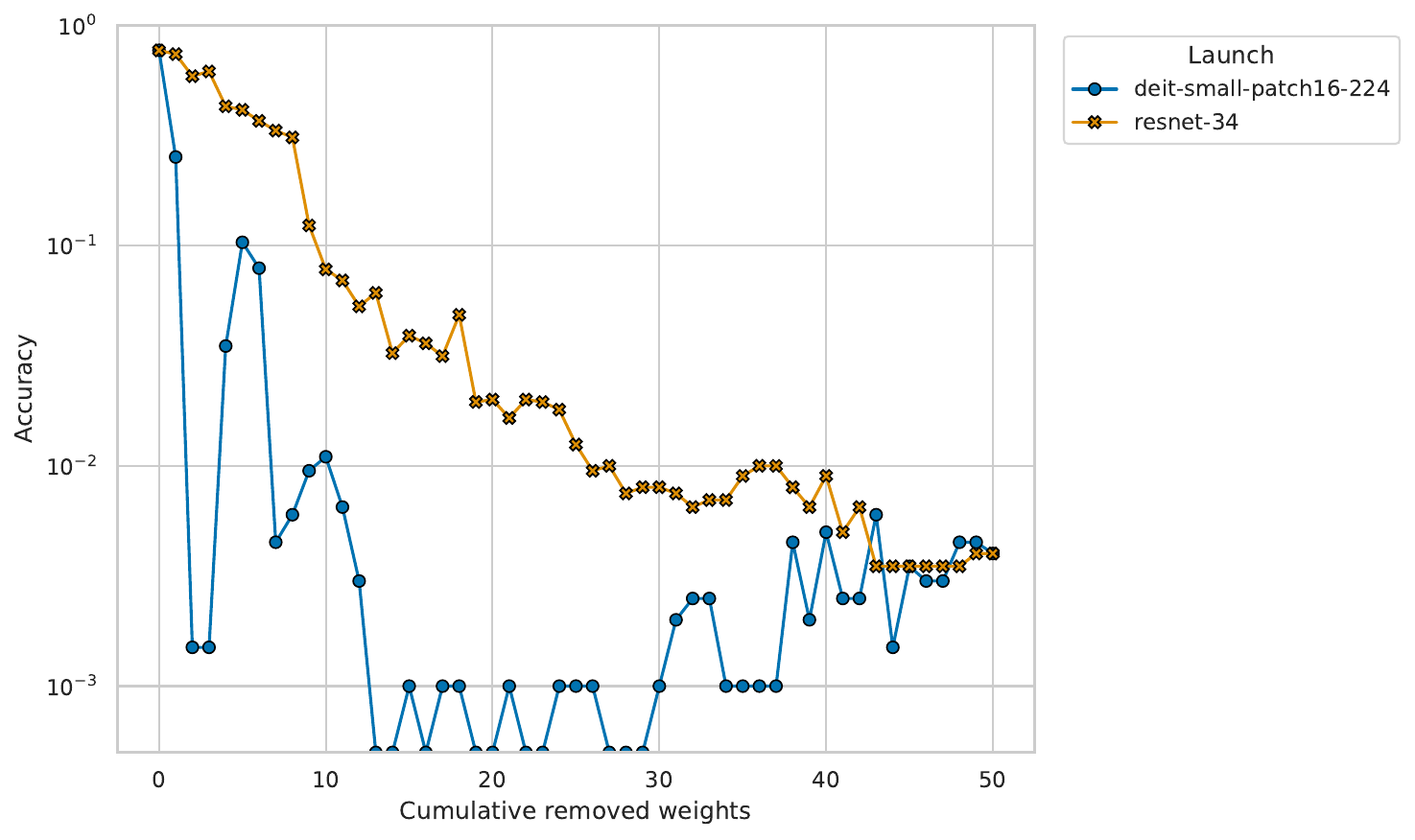}
    \label{fig:vision-all-parameter-gradient-dynamics-neg}
}
\caption{ImageNet accuracy dynamics under all-parameter gradient-based removal. One scalar parameter is removed per iteration.}
\label{fig:vision-all-parameter-gradient-dynamics}
\end{figure*}

\section{Perplexity Dynamics}
\label{app:perplexity-dynamics}

\begin{figure*}[t]
\centering
\subfigure[Super-Weight-inspired removal]{
    \includegraphics[width=0.48\textwidth]{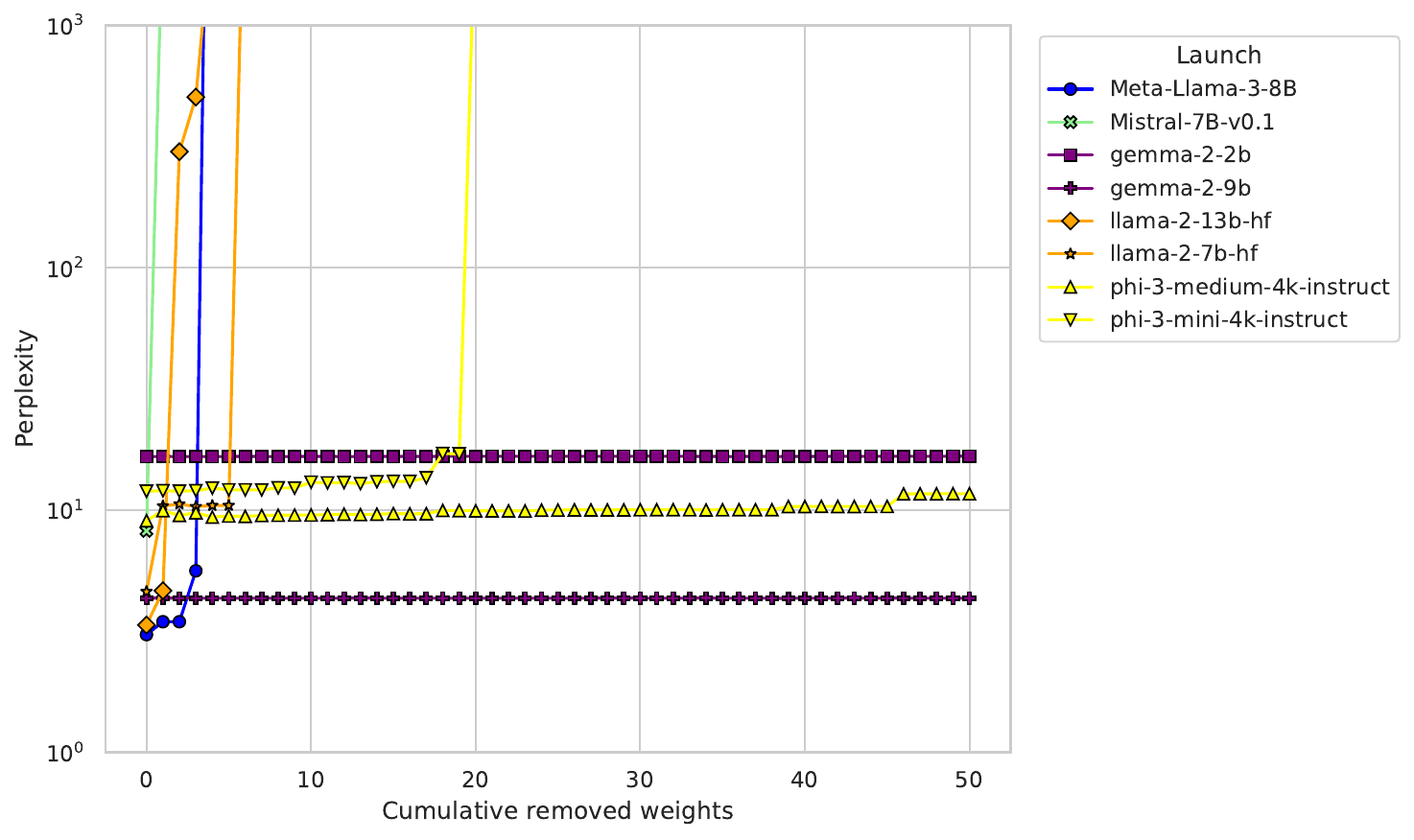}
}
\hfill
\subfigure[Massive-Weights-inspired removal]{
    \includegraphics[width=0.48\textwidth]{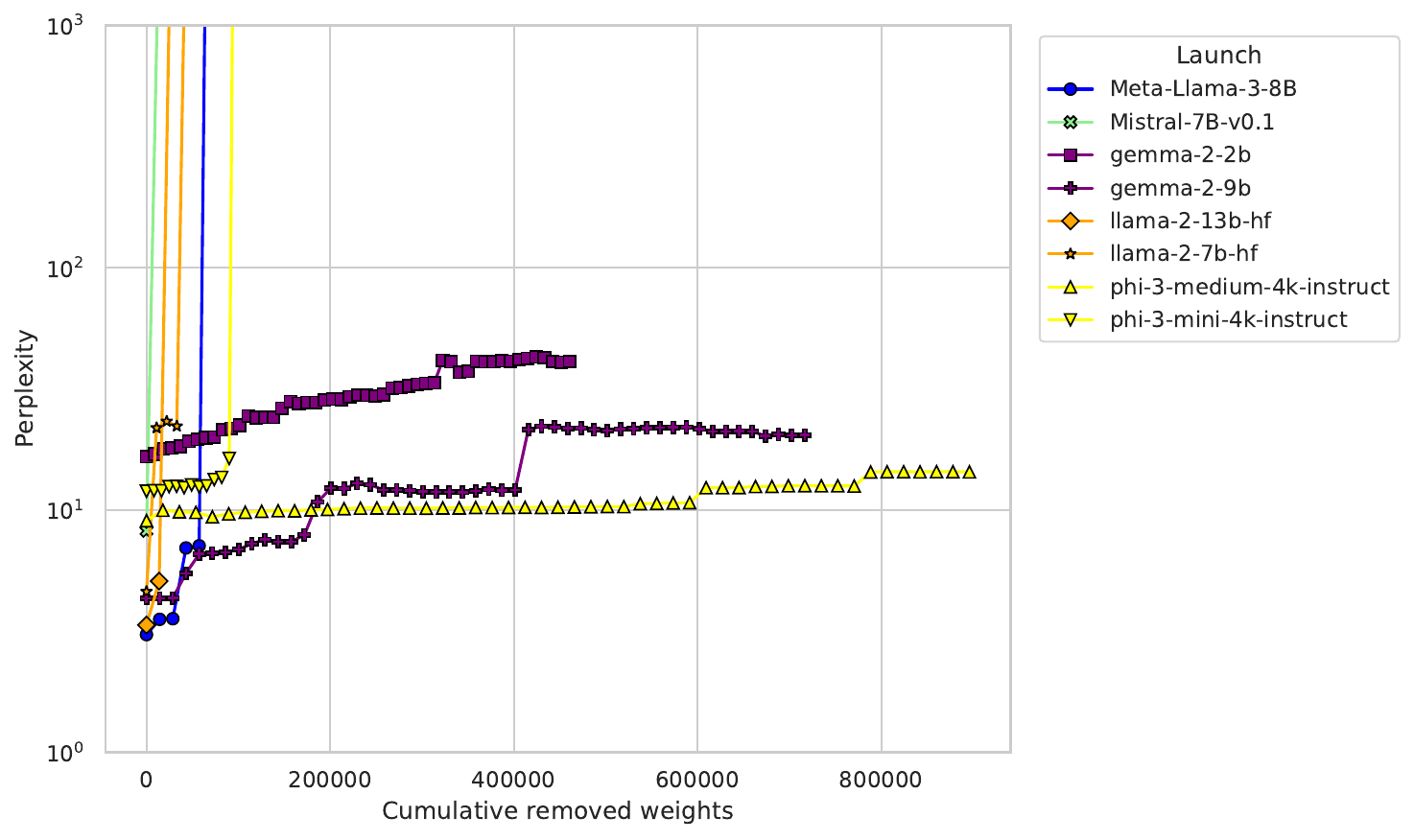}
}
\caption{LLM perplexity dynamics under the activation-based baselines. The plotted value is the arithmetic mean of CodeParrot and Tiny Shakespeare perplexity. SWI removes one scalar parameter per iteration, whereas MWI removes one complete parameter row.}
\label{fig:activation-based-perplexity-dynamics}
\end{figure*}

\begin{figure*}[t]
\centering
\subfigure[Absolute criterion, $|g_i w_i|$]{
    \includegraphics[width=0.48\textwidth]{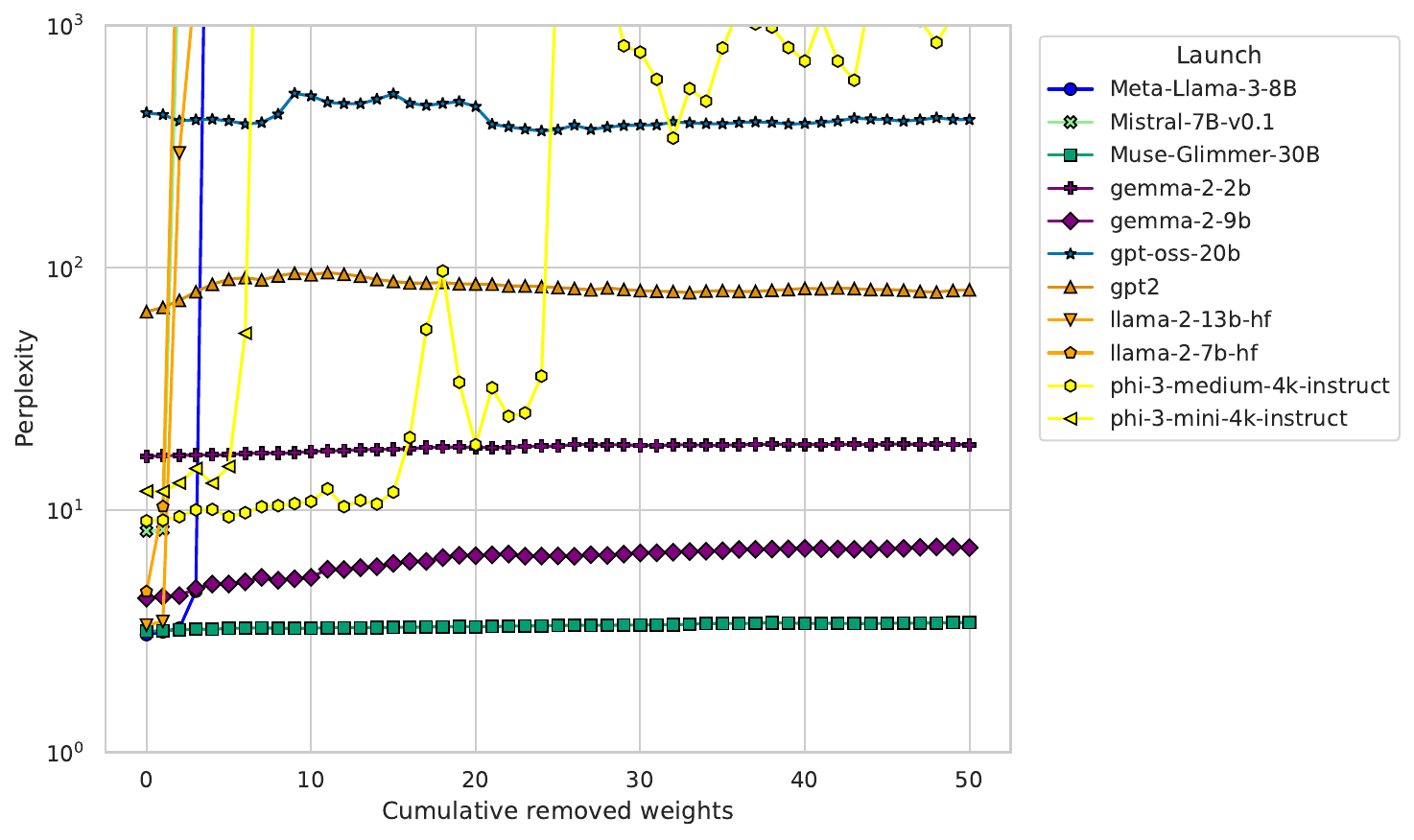}
}
\hfill
\subfigure[Signed criterion, $-g_i w_i$]{
    \includegraphics[width=0.48\textwidth]{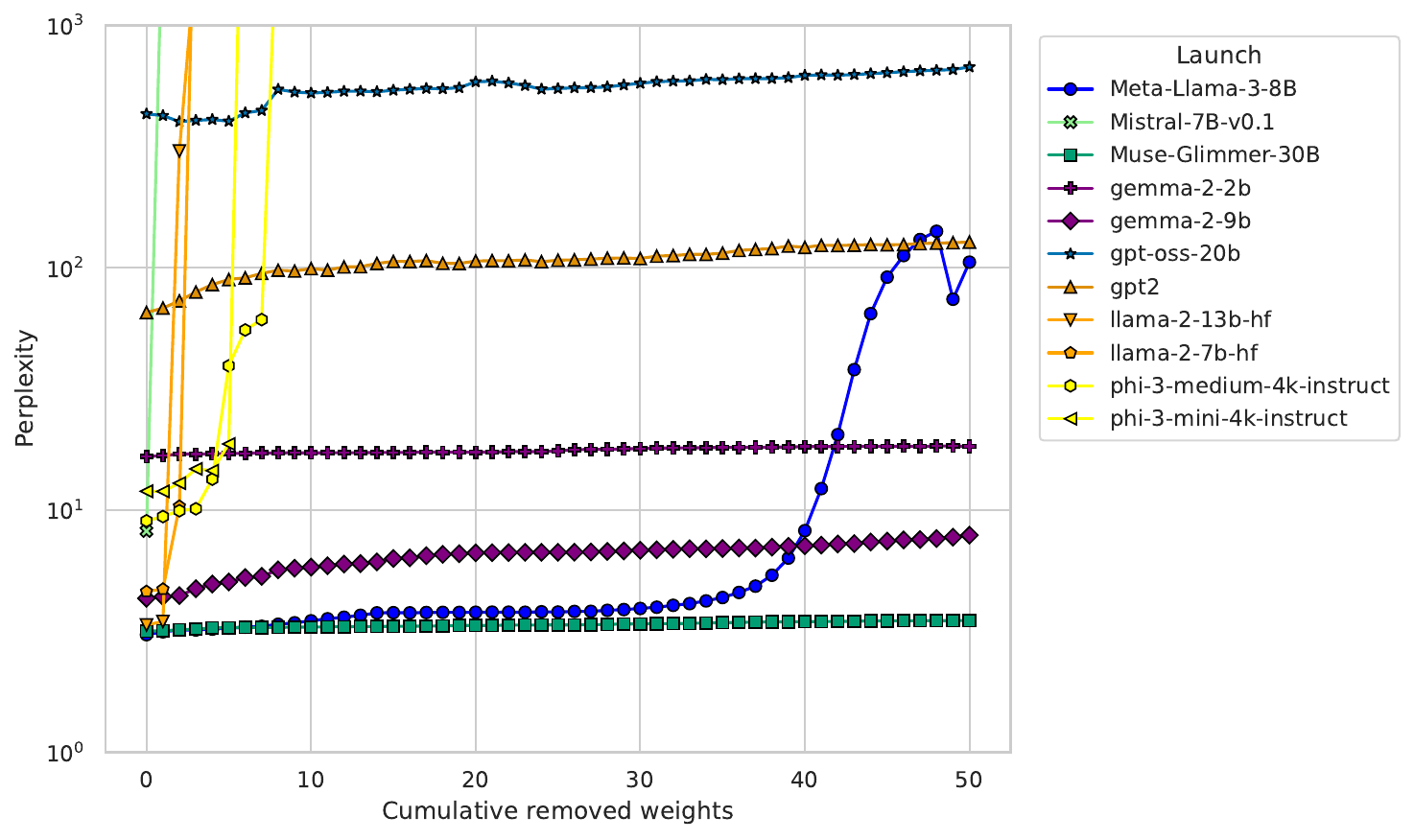}
}
\caption{LLM perplexity dynamics under gradient-based removal restricted to MLP\_DOWN layers. The plotted value is the arithmetic mean of CodeParrot and Tiny Shakespeare perplexity. One scalar parameter is removed per iteration.}
\label{fig:mlp-down-perplexity-dynamics}
\end{figure*}

\begin{figure*}[t]
\centering
\subfigure[Absolute criterion, $|g_i w_i|$]{
    \includegraphics[width=0.48\textwidth]{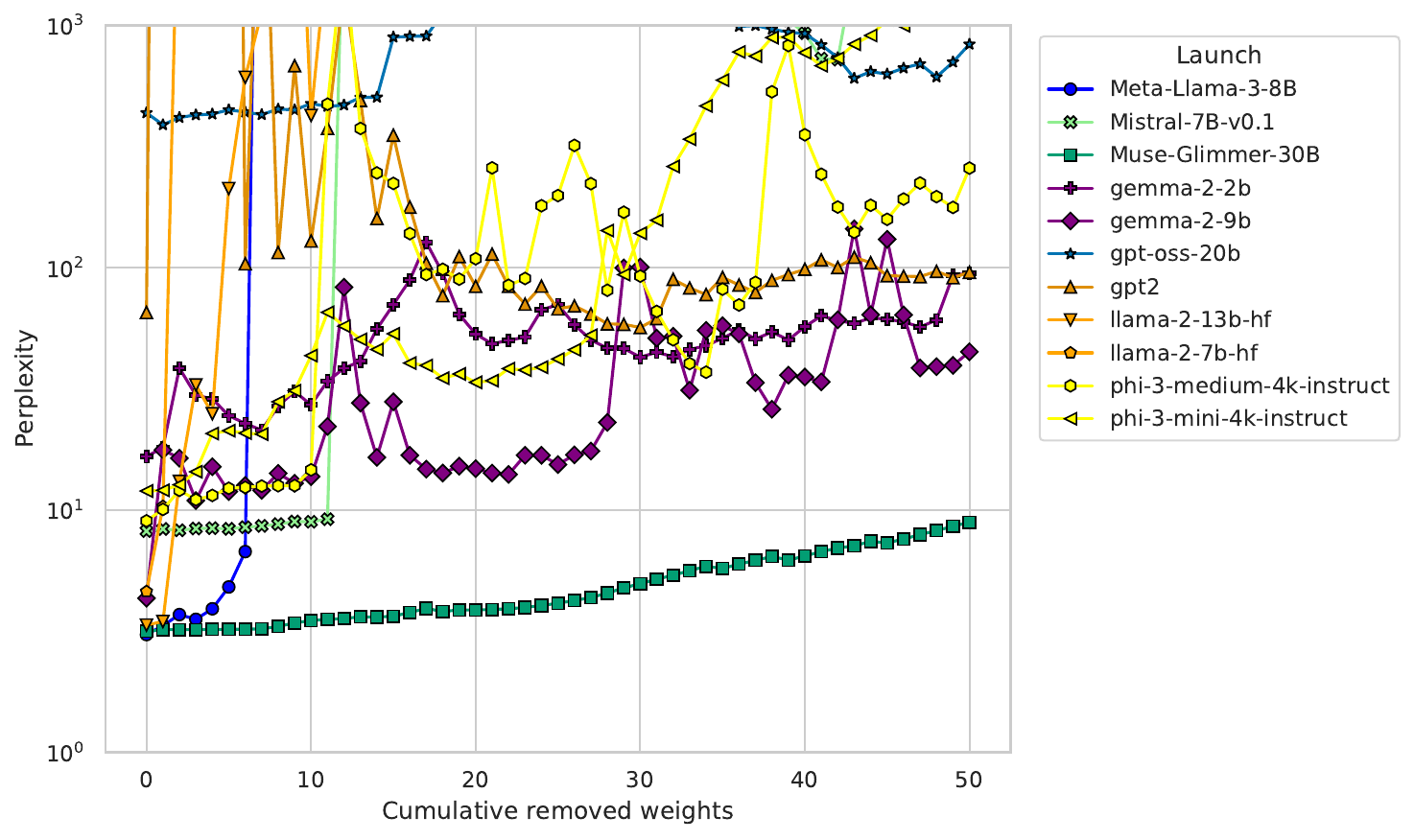}
}
\hfill
\subfigure[Signed criterion, $-g_i w_i$]{
    \includegraphics[width=0.48\textwidth]{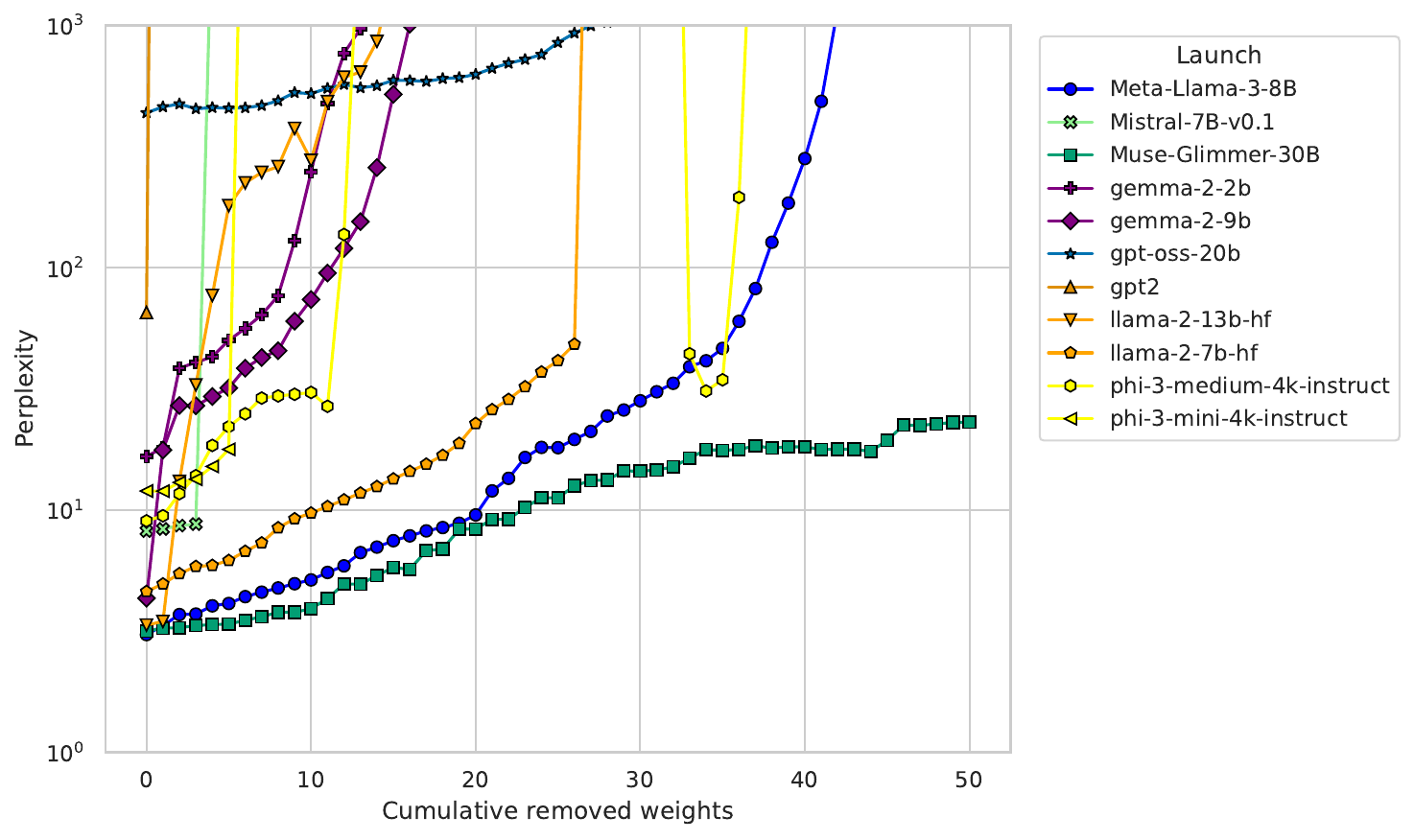}
}
\caption{LLM perplexity dynamics under all-parameter gradient-based removal. The plotted value is the arithmetic mean of CodeParrot and Tiny Shakespeare perplexity. One scalar parameter is removed per iteration.}
\label{fig:all-parameter-perplexity-dynamics}
\end{figure*}

Figures~\ref{fig:activation-based-perplexity-dynamics}--\ref{fig:all-parameter-perplexity-dynamics} show perplexity during the iterative LLM interventions. Each plotted value is the arithmetic mean of perplexity on CodeParrot and Tiny Shakespeare, evaluated on 25 held-out samples from each dataset. These plots provide a complementary degradation measure, particularly when the limited-sample benchmark-accuracy estimate changes only modestly. Because perplexity values depend on the underlying data distribution, the cross-dataset arithmetic mean should be interpreted only as a compact summary of these two fixed evaluations.

\section{Sparse Tensor-Matched Random Controls}
\label{app:sparse-random-controls}

\begin{figure*}[t]
\centering
\subfigure[Absolute criterion, $|g_i w_i|$]{
    \includegraphics[width=0.48\textwidth]{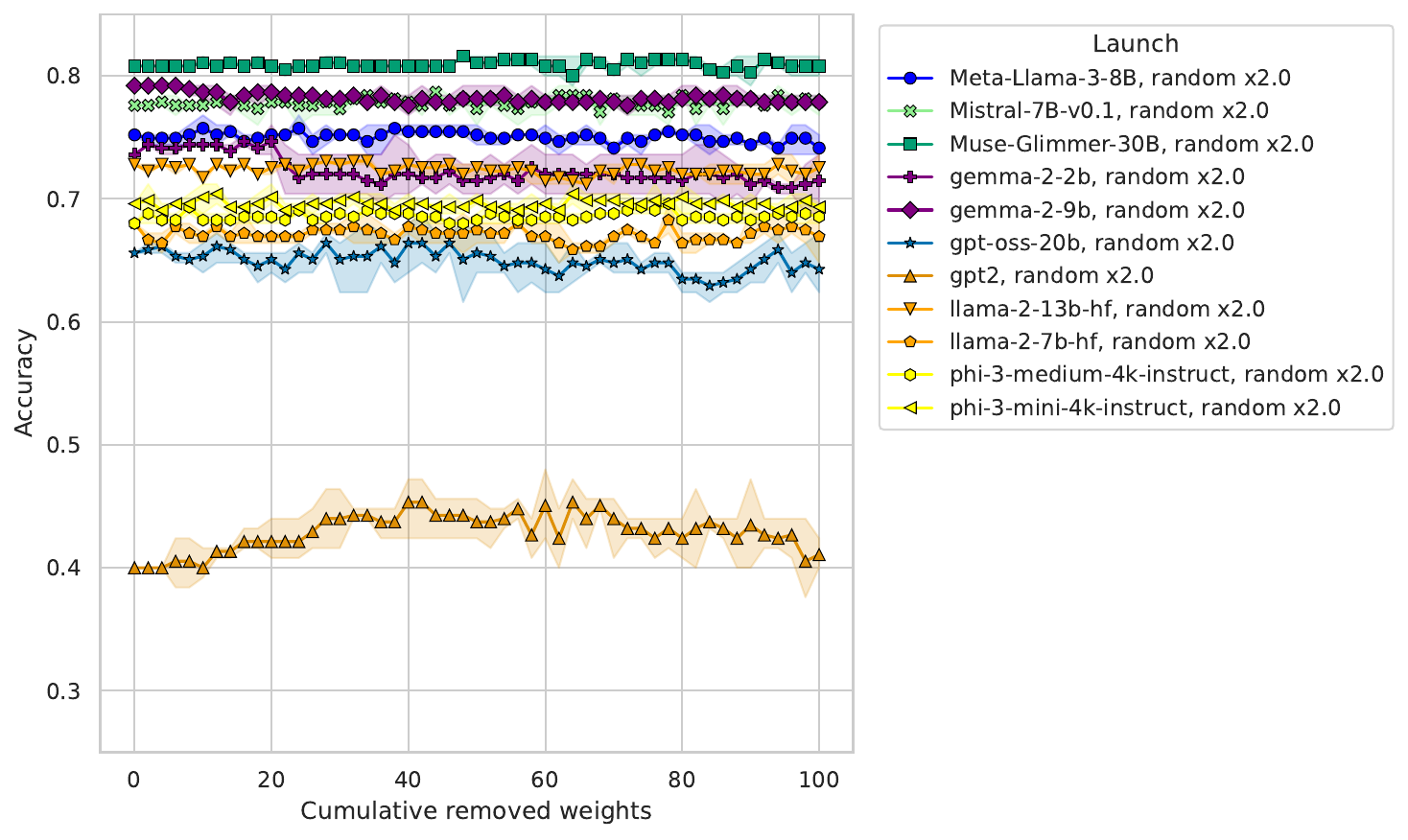}
}
\hfill
\subfigure[Signed criterion, $-g_i w_i$]{
    \includegraphics[width=0.48\textwidth]{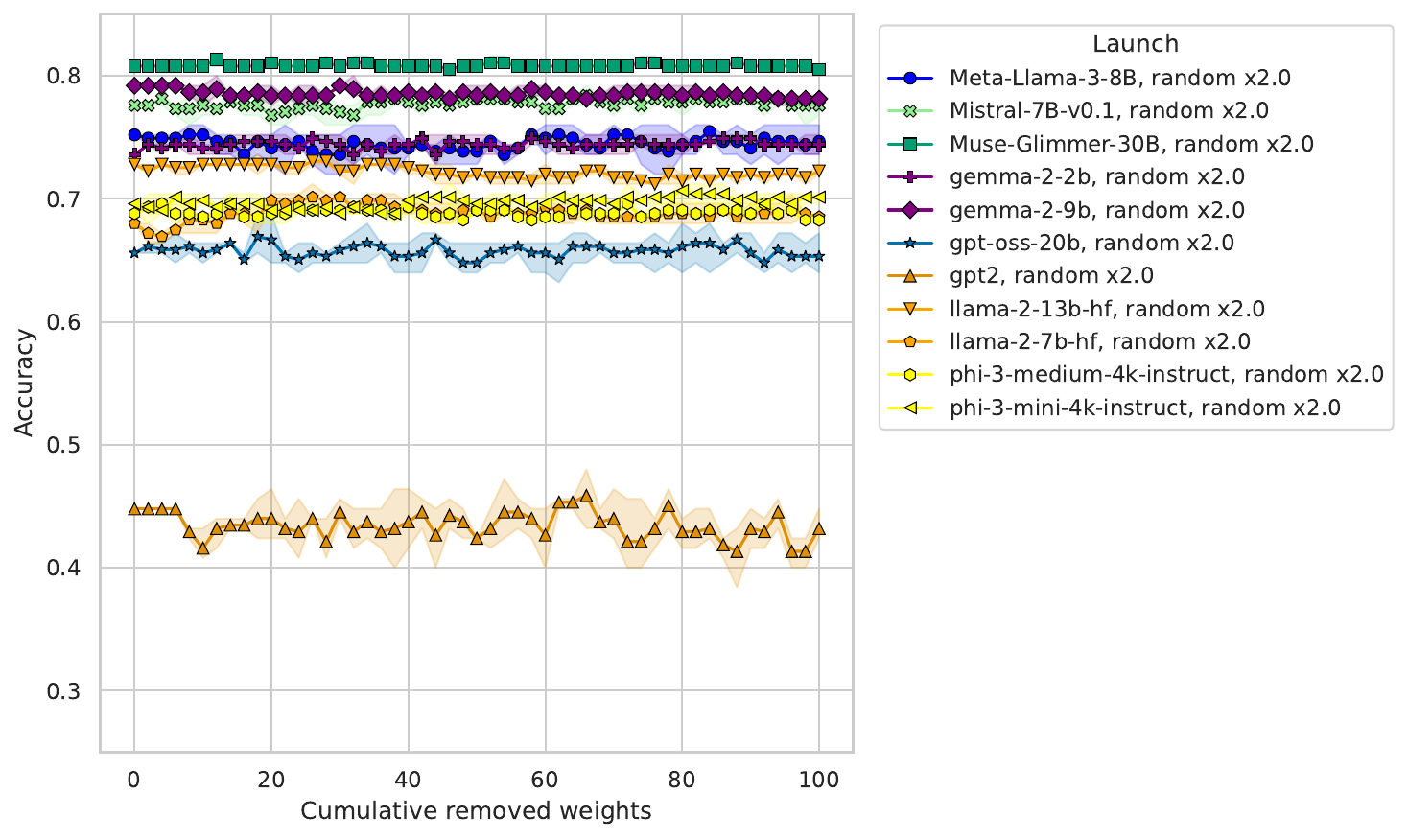}
}
\caption{LLM accuracy under twice-budget tensor-matched random removal. At each iteration, the controls remove twice as many parameters as the targeted method, with removals distributed across the same parameter tensors. Lines show the mean across three random trials; shaded regions span the observed minimum and maximum at each iteration.}
\label{fig:random-controls-llm-x2}
\end{figure*}

\begin{figure*}[t]
\centering
\subfigure[Absolute criterion, $|g_i w_i|$]{
    \includegraphics[width=0.48\textwidth]{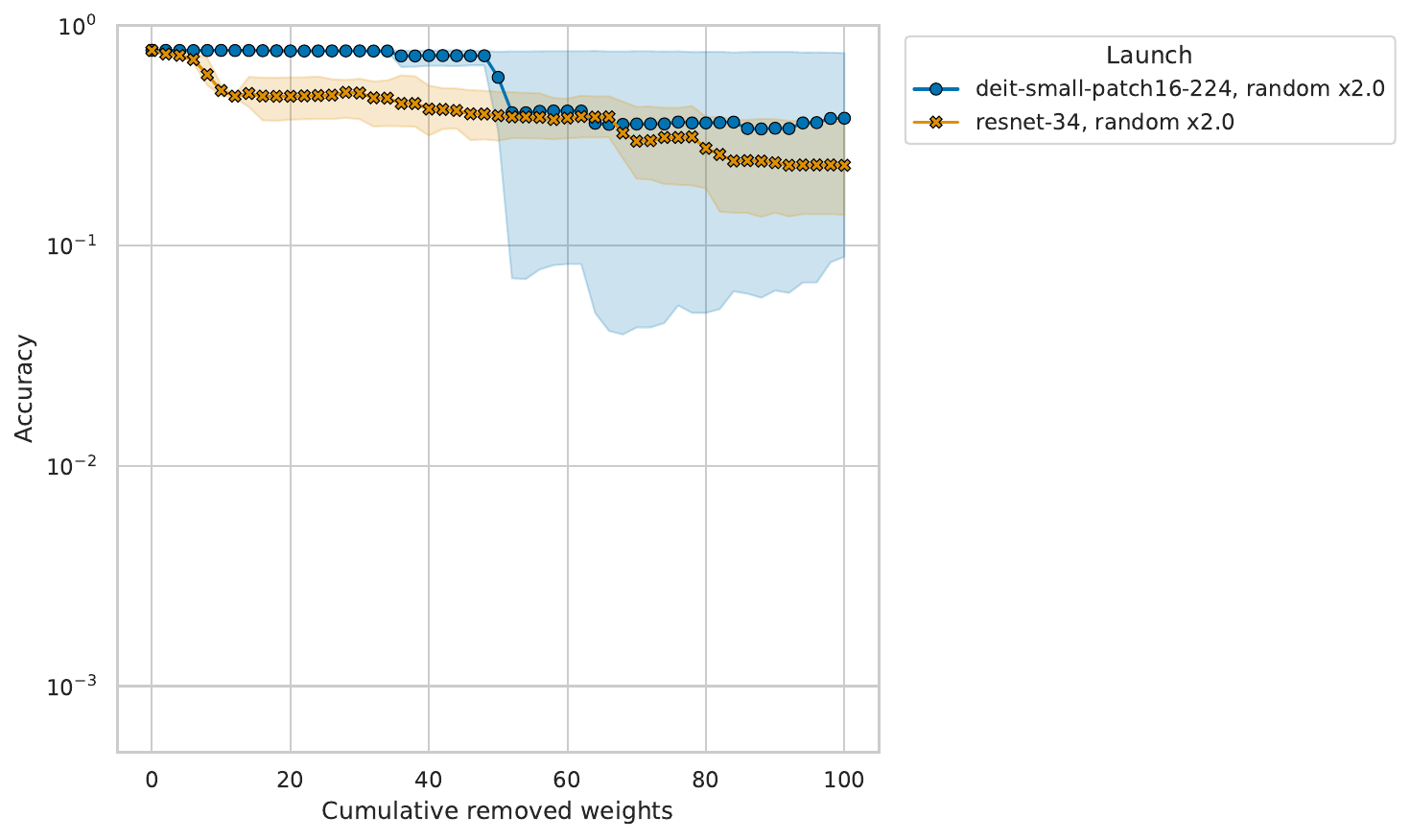}
}
\hfill
\subfigure[Signed criterion, $-g_i w_i$]{
    \includegraphics[width=0.48\textwidth]{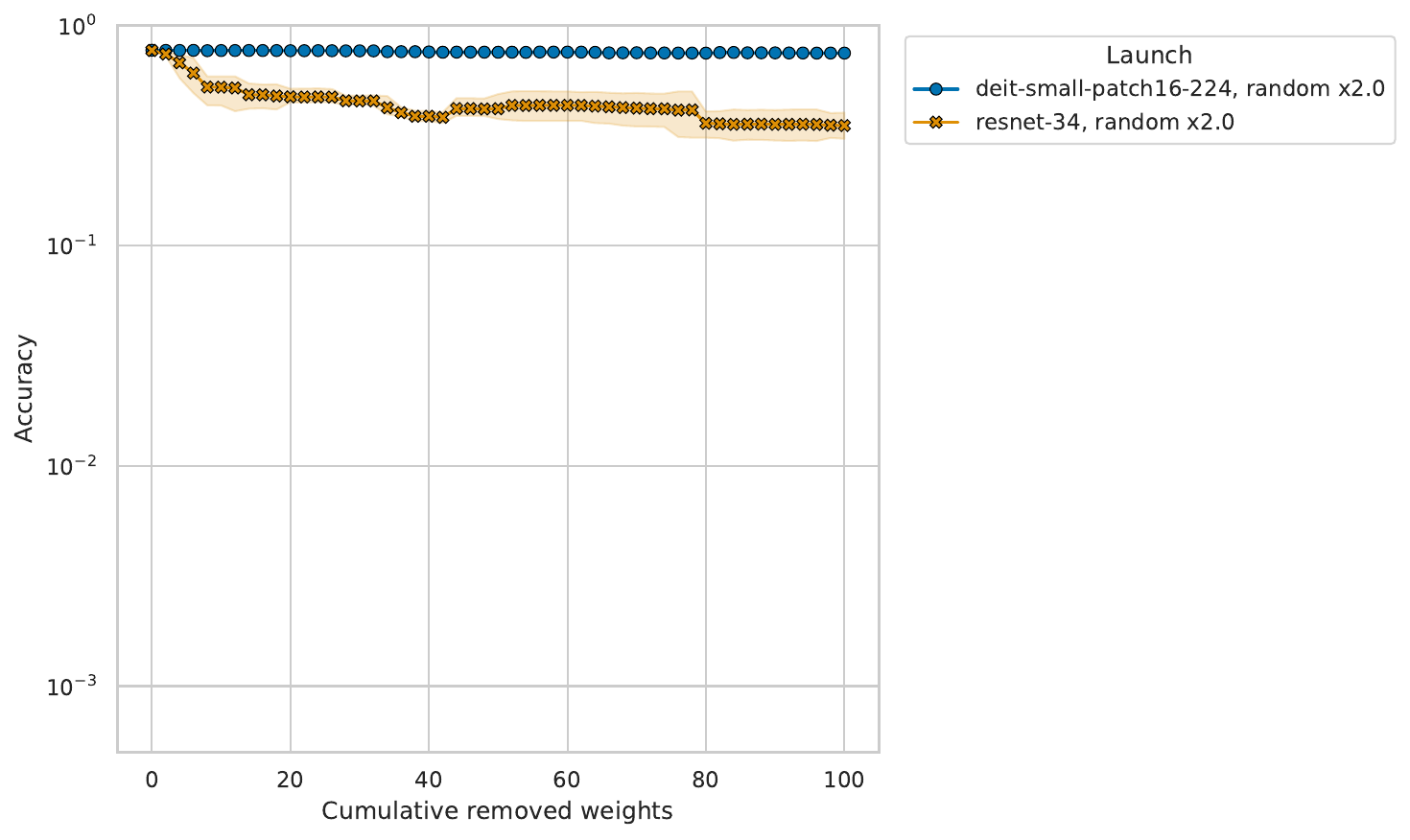}
}
\caption{ImageNet accuracy under twice-budget tensor-matched random removal. At each iteration, the controls remove twice as many parameters as the targeted method, with removals distributed across the same parameter tensors. Lines show the mean across three random trials; shaded regions span the observed minimum and maximum at each iteration.}
\label{fig:random-controls-image-x2}
\end{figure*}

\begin{figure*}[t]
\centering
\subfigure[LLMs]{
    \includegraphics[width=0.48\textwidth]{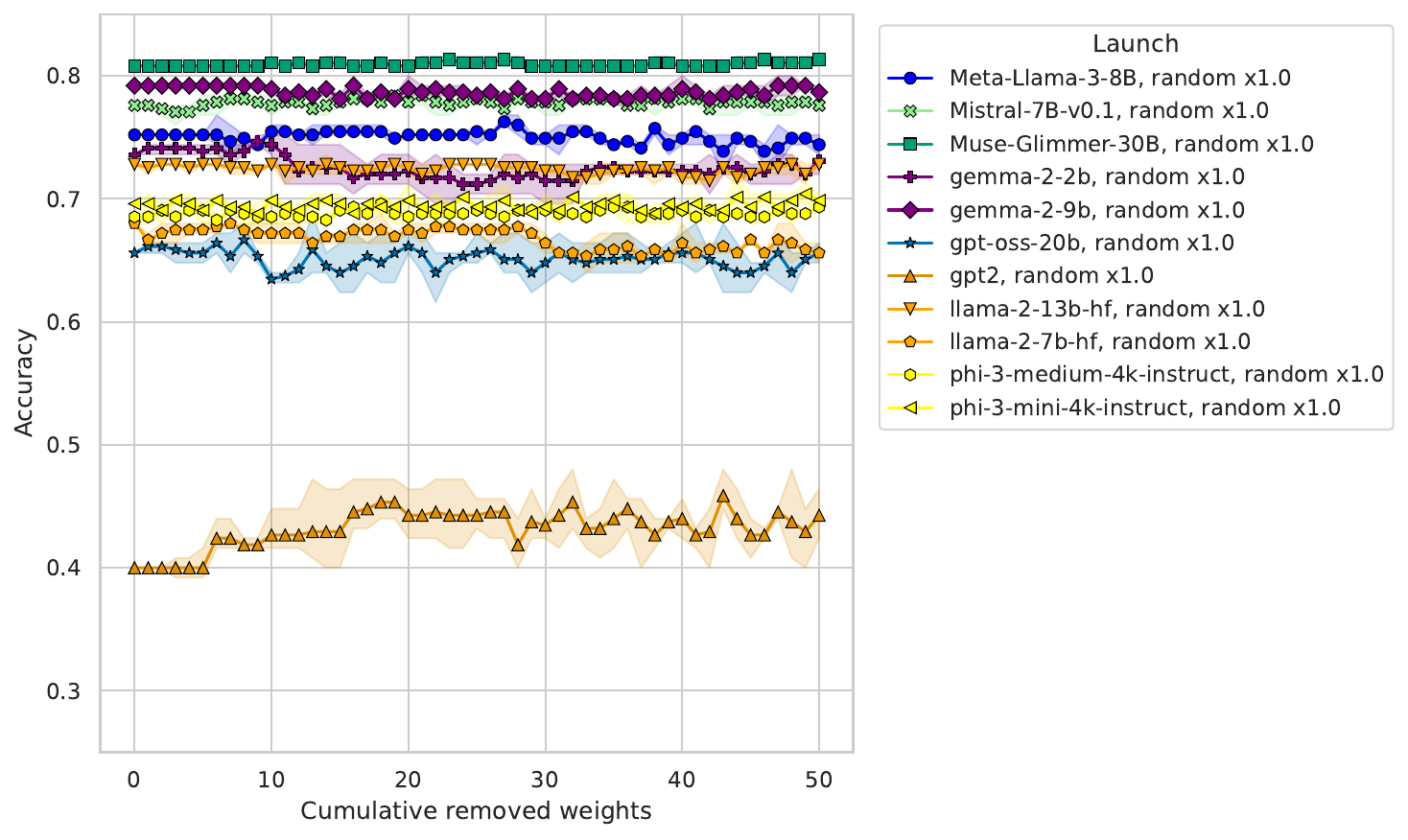}
}
\hfill
\subfigure[Image-classification models]{
    \includegraphics[width=0.48\textwidth]{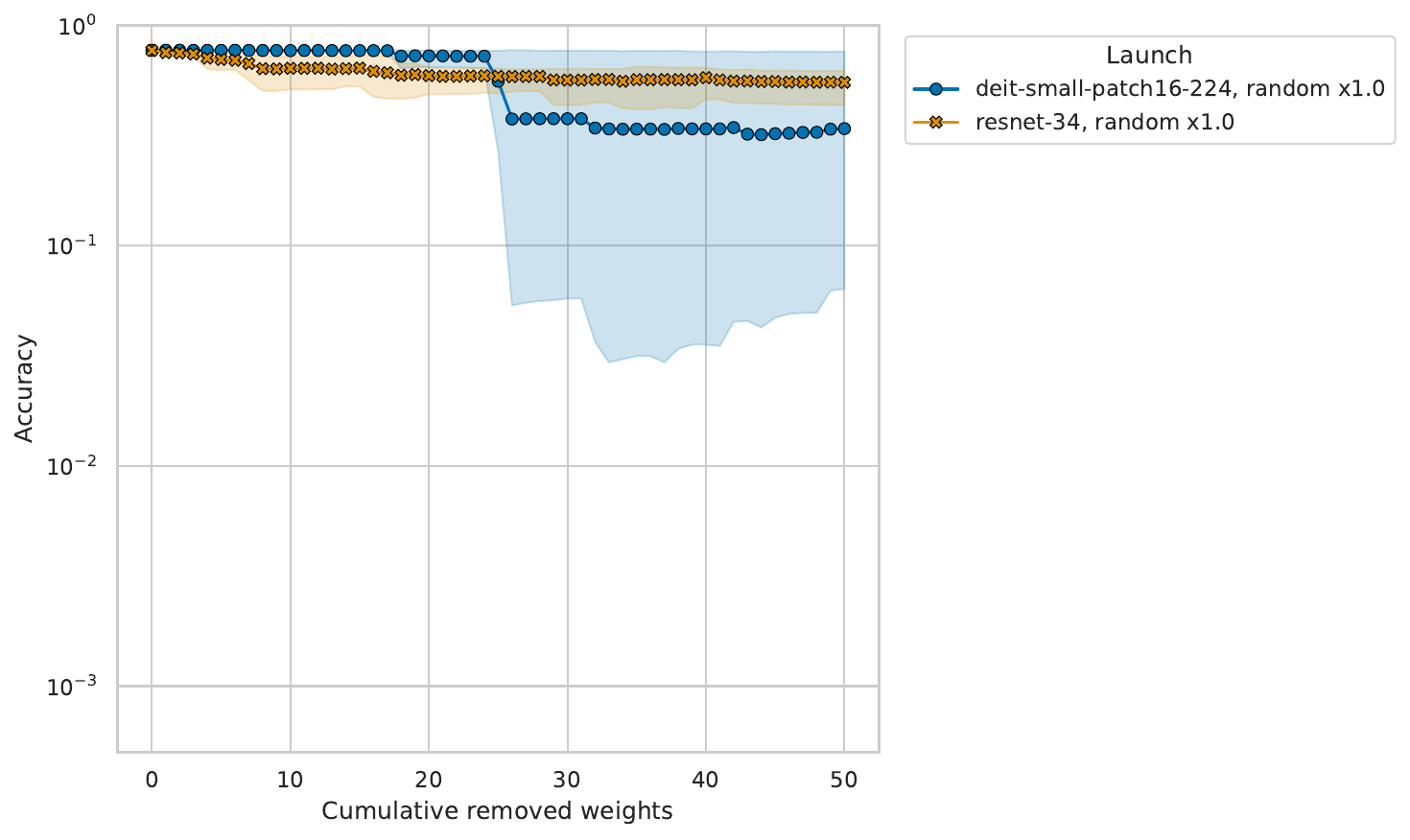}
}
\caption{Accuracy under equal-budget tensor-matched random removal for the $|g_i w_i|$ selection. Lines show the mean across three random trials; shaded regions span the observed minimum and maximum at each iteration.}
\label{fig:random-controls-abs-x1}
\end{figure*}

\begin{figure*}[t]
\centering
\subfigure[LLMs]{
    \includegraphics[width=0.48\textwidth]{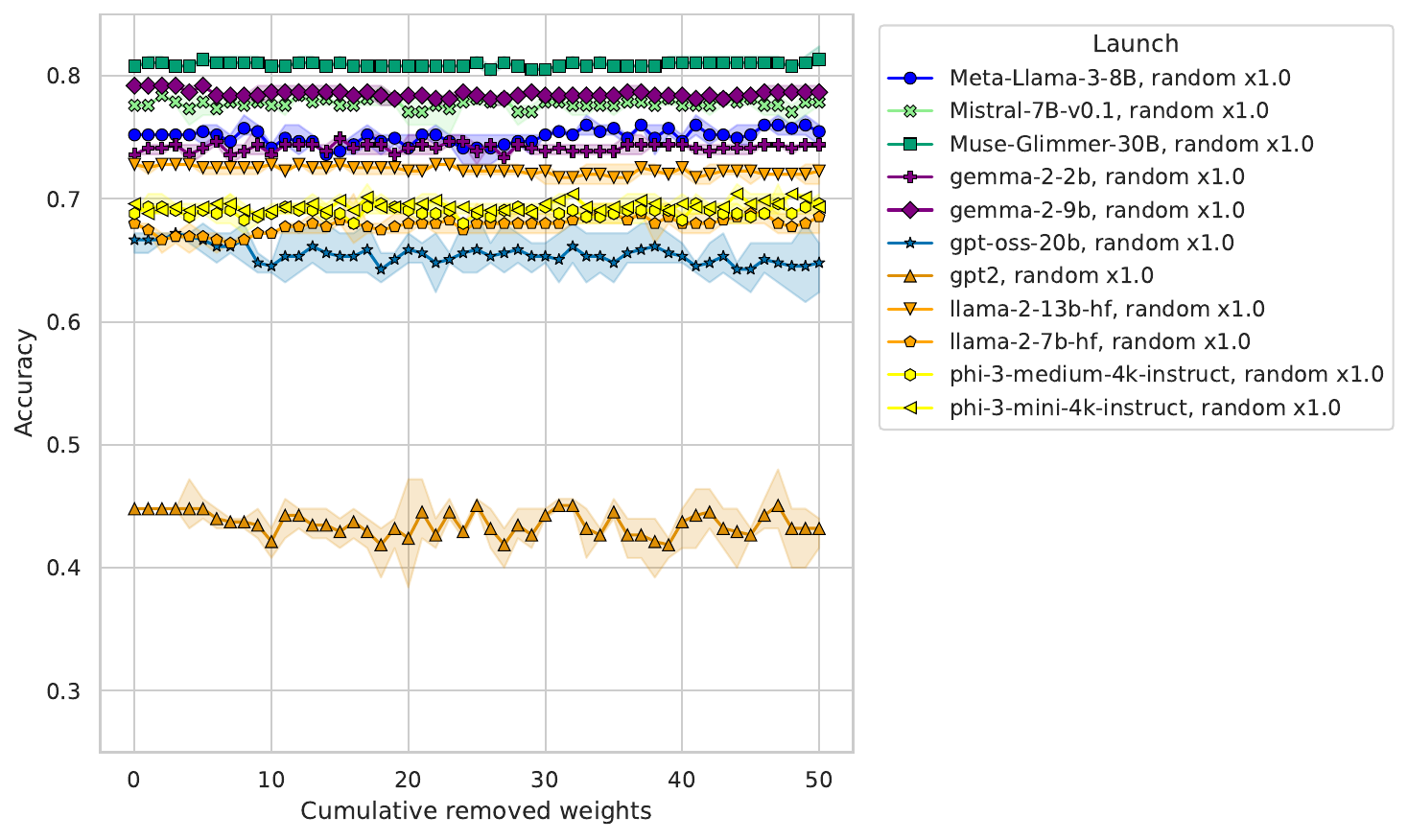}
}
\hfill
\subfigure[Image-classification models]{
    \includegraphics[width=0.48\textwidth]{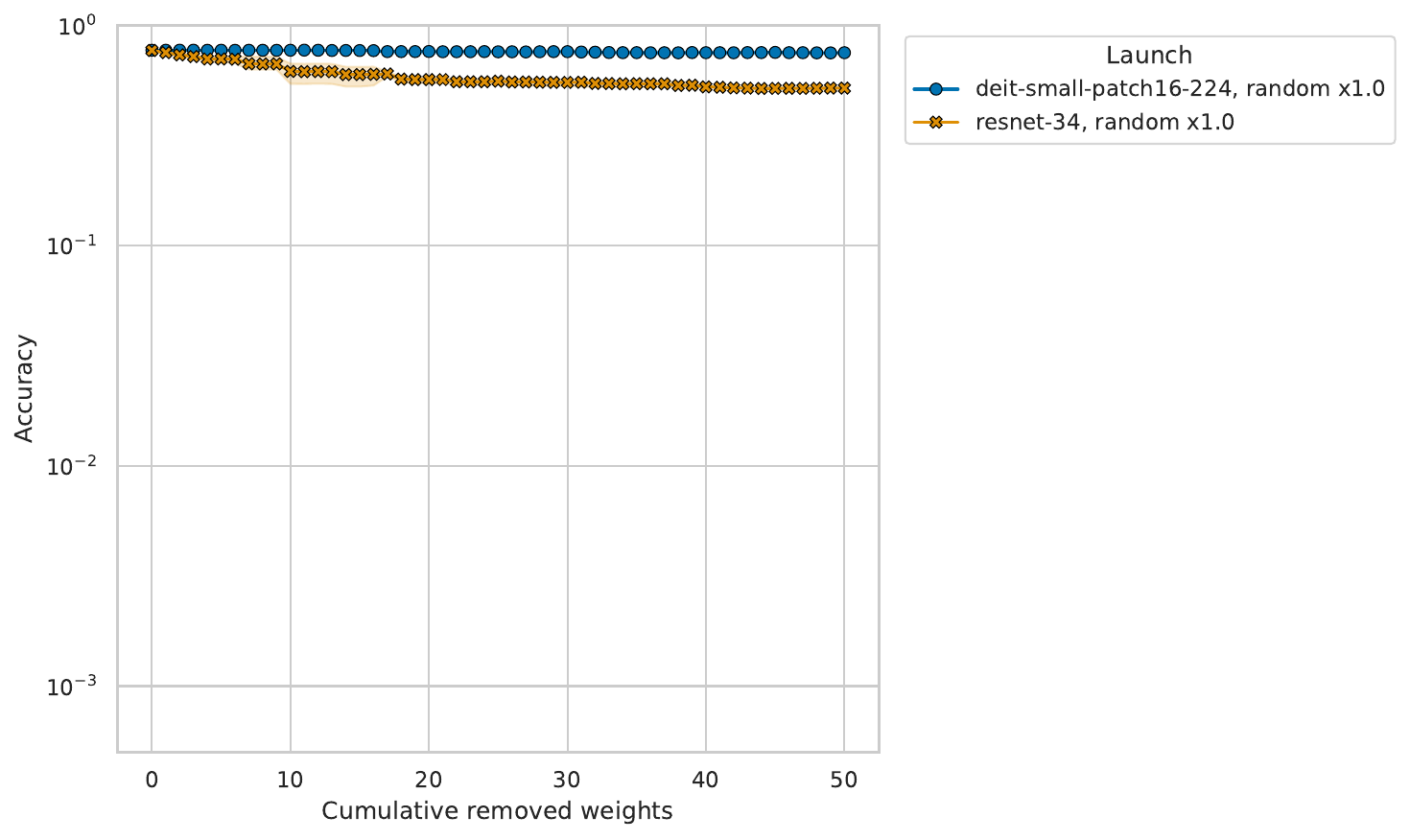}
}
\caption{Accuracy under equal-budget tensor-matched random removal for the $-g_i w_i$ selection. Lines show the mean across three random trials; shaded regions span the observed minimum and maximum at each iteration.}
\label{fig:random-controls-neg-x1}
\end{figure*}

Figures~\ref{fig:random-controls-llm-x2} and~\ref{fig:random-controls-image-x2} show the twice-budget controls for LLMs and image-classification models, respectively. Figures~\ref{fig:random-controls-abs-x1} and~\ref{fig:random-controls-neg-x1} show the equal-budget controls for both modalities. Every control preserves the number selected from each parameter tensor; the equal-budget trials remove the same number of parameters per iteration as the targeted method.

\section{Sparse-Removal Activation Dynamics}
\label{app:sparse-activation-dynamics}
\begin{figure*}[t]
\centering
\subfigure[Absolute criterion, $|g_i w_i|$]{
    \includegraphics[width=0.48\textwidth]{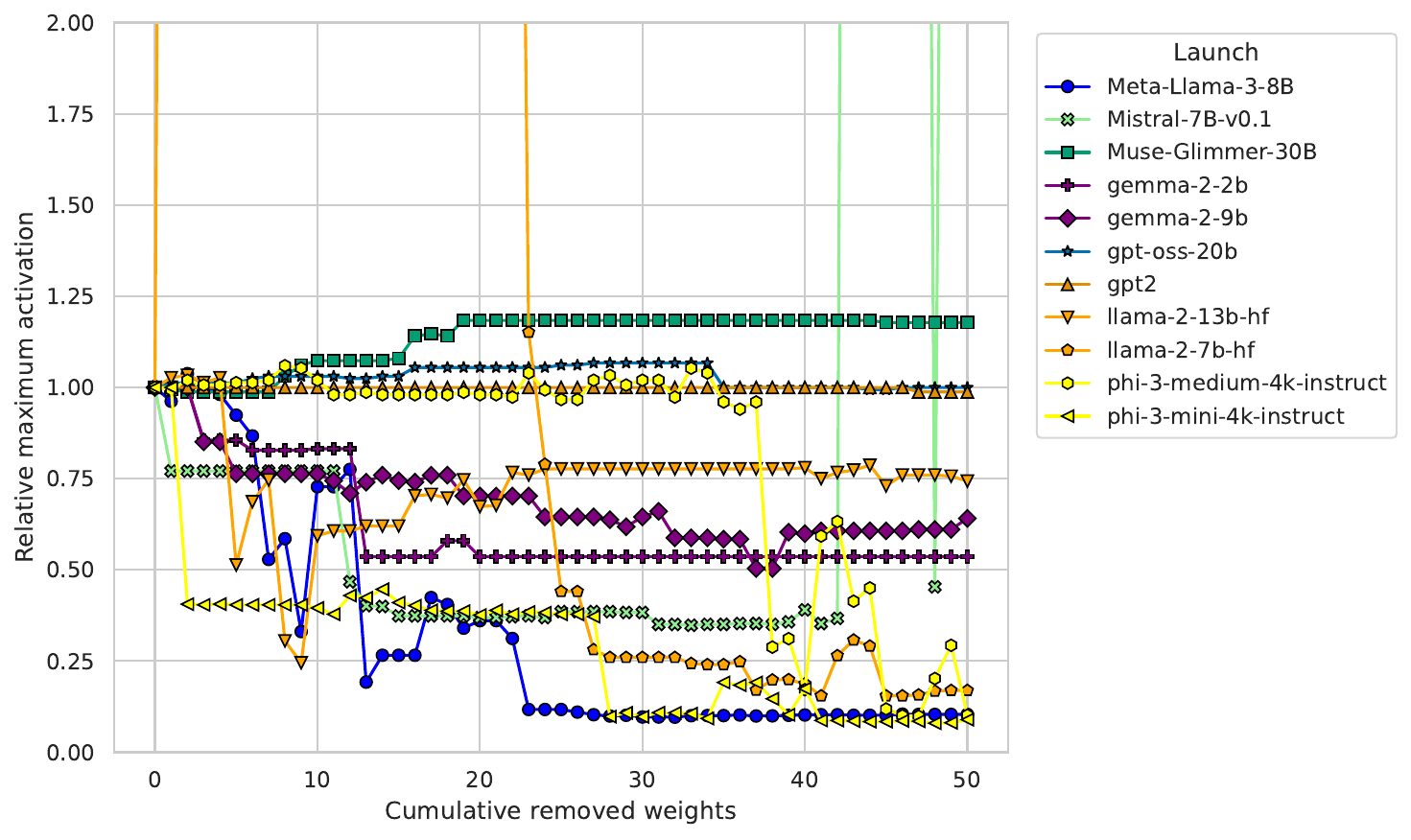}
    \label{fig:rm_weights_vs_act_grad_all_abs}
}
\hfill
\subfigure[Signed criterion, $-g_i w_i$]{
    \includegraphics[width=0.48\textwidth]{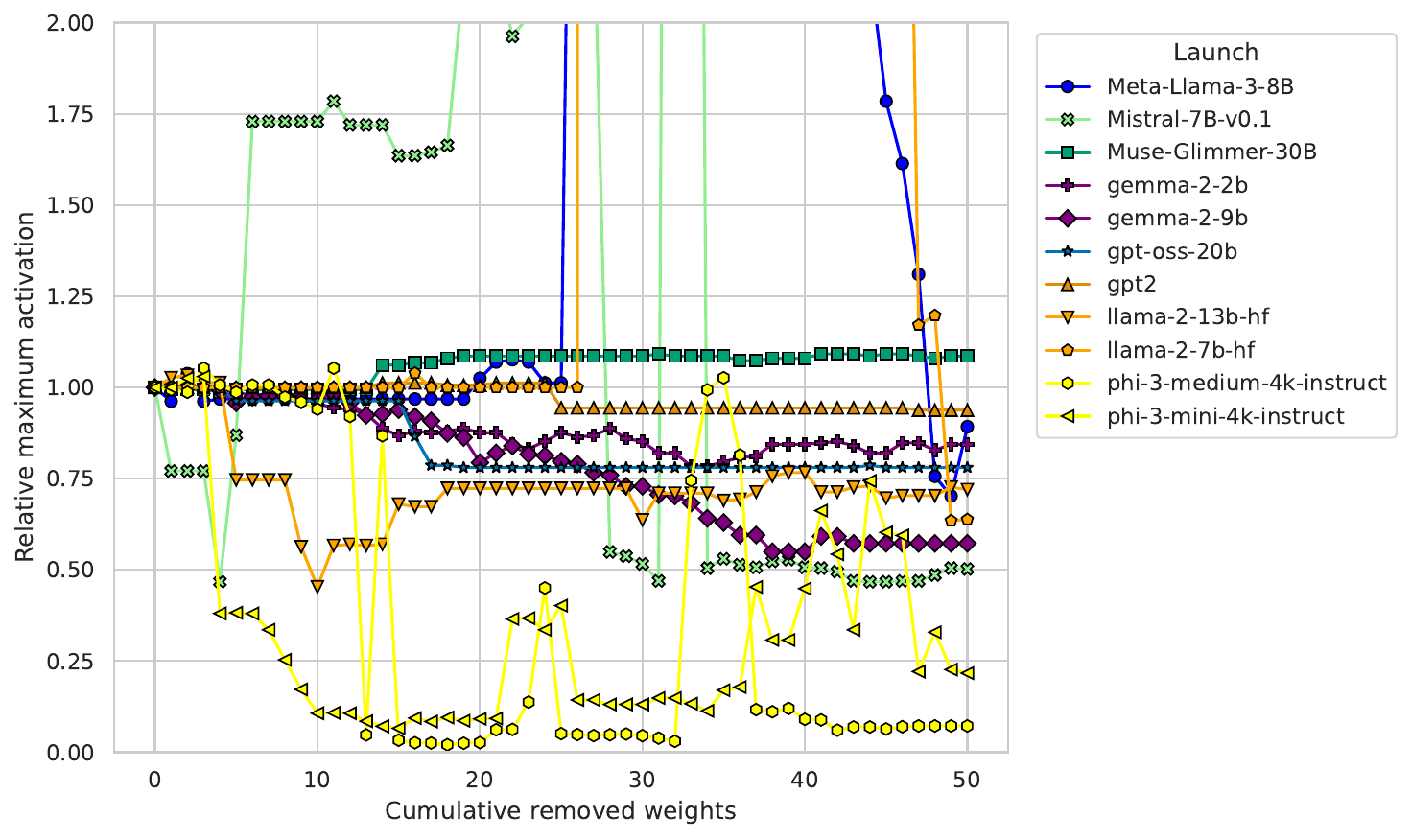}
    \label{fig:rm_weights_vs_act_grad_all_neg}
}
\caption{Relative maximum absolute activation across monitored module outputs during all-parameter LLM removal. Each trajectory is normalized by its value before removal. Values above 2 are clipped for readability.}
\label{fig:rm_weights_vs_act_grad_all}
\end{figure*}

Figure~\ref{fig:rm_weights_vs_act_grad_all} shows maxabs during all-parameter LLM removal, normalized by the unmodified value. The trajectories are non-monotonic; values above 2 are clipped for readability.

\section{Fixed-Fraction Weight Interventions}
\label{app:dense-experiments}
Detailed non-MNIST results for the 0.1\% interventions summarized in Table~\ref{tab:dense-mask-non-mnist-summary} are shown in Tables~\ref{tab:dense-mask-non-mnist-abs_w-0p1}--\ref{tab:dense-mask-non-mnist-neg_grad_x_w-0p1}. The corresponding results for 1\% masks are shown in Tables~\ref{tab:dense-mask-non-mnist-abs_w-1}--\ref{tab:dense-mask-non-mnist-neg_grad_x_w-1}. Complete machine-readable results are provided in the repository.

\paragraph{MNIST summary.}
The $|w_i|$ results are reported in Tables~\ref{tab:dense-mask-mnist-abs_w-0p1}--\ref{tab:dense-mask-mnist-abs_w-5}; the corresponding Taylor-score tables follow them. Weight magnitude most consistently identifies parameters whose removal suppresses maxabs: targeted $|w_i|$ removal is lower than matched random removal in every tested configuration and fraction. The $|g_i w_i|$ removal becomes nearly consistent only at the 5\% fraction, where it is lower in 7 of 8 configurations, while the signed criterion is generally not lower than random removal. Under retention, every available targeted result is higher than its matched random control. The largest median target-to-random retention ratio depends on the retained fraction: $|w_i|$ is largest at 0.1\%, whereas the gradient-based criteria are larger at 1\% and 5\%, with $-g_i w_i$ largest at both of those fractions. These results do not identify a criterion that is uniformly most strongly associated with extreme activations. The pattern occurs in normalization-free ReLU MLPs trained with both SGD and Adam, so it is not specific to transformers, normalization layers, large models, or adaptive optimization.

\paragraph{Excluding normalization and attention-sink parameters.}
To test whether these parameter types are necessary for the non-MNIST results, we repeat the fixed-fraction interventions after excluding normalization and configured attention-sink parameters from the eligible set. Table~\ref{tab:dense-mask-no-norms-no-sinks-summary} shows that the target--random relationship persists under this ablation. The $|g_i w_i|$ results cover 12 rather than 13 models because the corresponding Muse-Glimmer-30B launch is unavailable, and we have not run this ablation for the signed score.

\begin{table*}[t]
\centering
\small
\caption{Fixed-fraction maxabs results after excluding normalization and configured attention-sink parameters from the eligible set. Counts and median target-to-random ratios are computed as in Table~\ref{tab:dense-mask-non-mnist-summary}.}
\label{tab:dense-mask-no-norms-no-sinks-summary}
\begin{tabular}{llrrrr}
\toprule
Criterion & Mask & Removal lower & Median removal ratio & Retention higher & Median retention ratio \\
\midrule
$|w_i|$ & 0.1\% & 11/13 & 0.151 & 10/13 & 11.47 \\
$|g_i w_i|$ & 0.1\% & 9/12 & 0.225 & 11/12 & 13.74 \\
$|w_i|$ & 1\% & 13/13 & 0.126 & 11/13 & 20.32 \\
$|g_i w_i|$ & 1\% & 12/12 & 0.147 & 11/12 & 23.80 \\
\bottomrule
\end{tabular}
\end{table*}

\begin{table*}[t]
\centering
\small
\caption{Maximum absolute activations for the $|w_i|$ selection with a 0.1\% top-score mask. Random controls are matched per parameter tensor; for each seed, Random retained is the complement of Random removed. Repeated observations are reported as median [minimum--maximum]; when all observations are equal, only the single value is shown. Bold marks a target removal that is not below the random median or a target retention that is not above the random median.}
\label{tab:dense-mask-non-mnist-abs_w-0p1}
\begin{tabular}{|l|r|r|r|r|r|}
\hline
Model & Baseline & Top removed & Random removed & Top retained & Random retained \\
\hline
deit-small-patch16-224 & 35.51 & 14.52 & 22.25 [19.33--26.65] & 28.5 & 27.11 [22.49--33.03] \\
\hline
gemma-2-2b & 500 & 30.12 & 134 [131--137] & 408 & 334 [304--386] \\
\hline
gemma-2-9b & 524 & 39.75 & 138 [108.5--262] & 460 & 352 [330--484] \\
\hline
gpt-oss-20b & 41\,984 & 5\,504 & 41\,984 & 368 & 185 [94.5--247] \\
\hline
gpt2 & 2\,576 & 156 & 2\,400 [2\,304--2\,544] & 276 & 212 [76--268] \\
\hline
llama-2-13b-hf & 1\,200 & 2.5 & 57.75 [54--60.5] & 6\,912 & 14.25 [12.38--15] \\
\hline
llama-2-7b-hf & 2\,432 & 2.48 & 12.62 [12.19--12.62] & 3\,488 & 24.5 [16.62--29.88] \\
\hline
Meta-Llama-3-8B & 316 & 1 & 13 [12.19--14.62] & 118.5 & 7.38 [1.53--14.19] \\
\hline
Mistral-7B-v0.1 & 428 & 1 & 30.38 [18.12--30.38] & 298 & 11.94 [10.81--15.12] \\
\hline
Muse-Glimmer-30B & 324 & 83 & 135 [120.5--182] & \textbf{221} & 320 [318--320] \\
\hline
phi-3-medium-4k-instruct & 19\,328 & 6.78 & 390 [384--396] & 7\,808 & 30.25 [25.12--36] \\
\hline
phi-3-mini-4k-instruct & 7\,488 & 8.38 & 1\,552 [1\,384--1\,904] & 3\,344 & 30.25 [21.88--45.75] \\
\hline
resnet-34 & 63.57 & \textbf{19.22} & 18.72 [17.85--19.21] & 31.85 & 10.4 [8.66--10.42] \\
\hline
\end{tabular}
\end{table*}

\begin{table*}[t]
\centering
\small
\caption{Maximum absolute activations across monitored module outputs for the $|g_i w_i|$ selection with a 0.1\% top-score mask. Random controls are matched per parameter tensor; for each seed, Random retained is the complement of Random removed. Repeated observations are reported as median [minimum--maximum]; when all observations are equal, only the single value is shown. Bold marks a target removal that is not below the random median or a target retention that is not above the random median.}
\label{tab:dense-mask-non-mnist-abs_grad_x_w-0p1}
\begin{tabular}{|l|r|r|r|r|r|}
\hline
Model & Baseline & Top removed & Random removed & Top retained & Random retained \\
\hline
deit-small-patch16-224 & 35.5 & 16.54 & 24.38 [21.81--28.23] & 27.65 & 17.11 [12.16--27.01] \\
\hline
gemma-2-2b & 502 & 41.25 & 206 [145--288] & 520 & 202 [179--203] \\
\hline
gemma-2-9b & 524 & 84.5 & 224 [161--264] & \textbf{308} & 544 [502--564] \\
\hline
gpt2 & 2\,576 & 213 & 1\,064 [166--1\,912] & 1\,224 & 31 [17--51.75] \\
\hline
Meta-Llama-3-8B & 316 & 8.44 & 9.38 [8.81--11.62] & 204 & 32.75 [22.75--34.25] \\
\hline
llama-2-13b-hf & 1\,200 & 3.02 & 7.59 [4.81--17.5] & 4\,416 & 20.38 [18--20.88] \\
\hline
llama-2-7b-hf & 2\,432 & \textbf{6.25} & 6.19 [5.72--7.62] & 358 & 35 [32.5--39] \\
\hline
Muse-Glimmer-30B & 326 & 77.5 & 165 [135--250] & 414 & 274 [253--290] \\
\hline
phi-3-medium-4k-instruct & 19\,328 & 10.62 & 18.75 [14.94--29] & 4\,000 & 20.62 [11.88--35.75] \\
\hline
phi-3-mini-4k-instruct & 7\,552 & \textbf{13.62} & 13.19 [9.75--36] & 4\,448 & 44.5 [40.75--49] \\
\hline
resnet-34 & 63.55 & 27.25 & 101.4 [70.83--150.3] & 38.12 & 12.18 [9.48--13.34] \\
\hline
Mistral-7B-v0.1 & 428 & 20.12 & 37.5 [27.12--54.25] & 169 & 26.75 [24.38--46] \\
\hline
gpt-oss-20b & 41\,984 & 2\,224 & 5\,152 [3\,392--20\,736] & 9\,920 & 204 [190--252] \\
\hline
\end{tabular}
\end{table*}

\begin{table*}[t]
\centering
\small
\caption{Maximum absolute activations across monitored module outputs for the $-g_i w_i$ selection with a 0.1\% top-score mask. Random controls are matched per parameter tensor; for each seed, Random retained is the complement of Random removed. Repeated observations are reported as median [minimum--maximum]; when all observations are equal, only the single value is shown. Bold marks a target removal that is not below the random median or a target retention that is not above the random median.}
\label{tab:dense-mask-non-mnist-neg_grad_x_w-0p1}
\begin{tabular}{|l|r|r|r|r|r|}
\hline
Model & Baseline & Top removed & Random removed & Top retained & Random retained \\
\hline
deit-small-patch16-224 & 35.5 & 27.23 & 29.07 [27.77--32.9] & 23.83 & 12.66 [10.33--21.63] \\
\hline
gemma-2-2b & 502 & 126 & 422 [350--450] & 380 & 172 [109--286] \\
\hline
gemma-2-9b & 524 & 232 & 324 [250--386] & \textbf{214} & 394 [322--500] \\
\hline
gpt2 & 2\,576 & \textbf{2\,432} & 2\,160 [2\,096--3\,088] & 118 & 16.25 [10.19--17.62] \\
\hline
Meta-Llama-3-8B & 316 & 14.44 & 68 [42.5--130] & 35.5 & 24.25 [22.38--30.75] \\
\hline
llama-2-13b-hf & 1\,200 & 73 & 390 [159--952] & 100.5 & 16.88 [14--17.62] \\
\hline
llama-2-7b-hf & 2\,432 & 700 & 1\,000 [354--9\,024] & 84 & 32.75 [26.25--34.75] \\
\hline
Muse-Glimmer-30B & 326 & 113.5 & 262 [191--270] & 394 & 288 [266--300] \\
\hline
phi-3-medium-4k-instruct & 19\,328 & 171 & 426 [216--6\,752] & 4\,832 & 21.25 [16.5--43.75] \\
\hline
phi-3-mini-4k-instruct & 7\,552 & 101 & 314 [129--2\,024] & 2\,368 & 50.25 [48.5--54.75] \\
\hline
resnet-34 & 63.55 & \textbf{1\,323} & 98.32 [86.94--153.7] & 63.84 & 11.01 [9.82--19.2] \\
\hline
Mistral-7B-v0.1 & 428 & 102 & 178 [108--205] & 150 & 18.5 [16.25--20.12] \\
\hline
gpt-oss-20b & 41\,984 & \textbf{9\,472} & 6\,208 [5\,024--9\,280] & 7\,584 & 192 [173--200] \\
\hline
\end{tabular}
\end{table*}

\begin{table*}[t]
\centering
\small
\caption{Maximum absolute activations for the $|w_i|$ selection with a 1\% top-score mask. Random controls are matched per parameter tensor; for each seed, Random retained is the complement of Random removed. Repeated observations are reported as median [minimum--maximum]; when all observations are equal, only the single value is shown. Bold marks a target removal that is not below the random median or a target retention that is not above the random median.}
\label{tab:dense-mask-non-mnist-abs_w-1}
\begin{tabular}{|l|r|r|r|r|r|}
\hline
Model & Baseline & Top removed & Random removed & Top retained & Random retained \\
\hline
deit-small-patch16-224 & 35.51 & 8.24 & 14.9 [13.04--15.39] & 29.25 & 22.63 [16.69--27.67] \\
\hline
gemma-2-2b & 500 & 23.25 & 131 [131--256] & 370 & 241 [235--266] \\
\hline
gemma-2-9b & 524 & 32 & 107.5 [99.5--164] & 304 & 186 [165--256] \\
\hline
gpt-oss-20b & 41\,984 & 3\,328 & 41\,728 [41\,728--41\,984] & 368 & 260 [187--344] \\
\hline
gpt2 & 2\,576 & 19.25 & 2\,304 [2\,272--2\,336] & 552 & 65.5 [38--130] \\
\hline
llama-2-13b-hf & 1\,200 & 1.95 & 41 [39.75--48.75] & 24\,960 & 10.5 [9.31--12.88] \\
\hline
llama-2-7b-hf & 2\,432 & 1.23 & 12.38 [12.19--12.62] & 68\,608 & 10.88 [10.31--14] \\
\hline
Meta-Llama-3-8B & 316 & 1 & 11.44 [10.62--12] & 856 & 31.5 [21.5--41.25] \\
\hline
Mistral-7B-v0.1 & 428 & 1 & 30.38 [12.69--30.38] & 278 & 28.88 [20.88--41.75] \\
\hline
Muse-Glimmer-30B & 324 & 65 & 162 [130--176] & \textbf{231} & 300 [280--308] \\
\hline
phi-3-medium-4k-instruct & 19\,328 & 3.89 & 186 [180--187] & 7\,264 & 12.75 [10.56--13.69] \\
\hline
phi-3-mini-4k-instruct & 7\,488 & 3.64 & 14.75 [13.69--18] & 2\,432 & 15.88 [12--17.12] \\
\hline
resnet-34 & 63.57 & 6.73 & 13.24 [12.49--14.46] & 333.4 & 16.02 [14.14--17.79] \\
\hline
\end{tabular}
\end{table*}

\begin{table*}[t]
\centering
\small
\caption{Maximum activations for the $|g_i w_i|$ selection with a 1\% top-score mask. Random controls are matched per parameter tensor; for each seed, Random retained is the complement of Random removed. Repeated observations are reported as median [minimum--maximum]; when all observations are equal, only the single value is shown. Bold marks a target removal that is not below the random median or a target retention that is not above the random median.}
\label{tab:dense-mask-non-mnist-abs_grad_x_w-1}
\begin{tabular}{|l|r|r|r|r|r|}
\hline
Model & Baseline & Top removed & Random removed & Top retained & Random retained \\
\hline
deit-small-patch16-224 & 35.5 & 12.94 & 20.78 [15.23--24] & 28.05 & 17.67 [13.64--20.98] \\
\hline
gemma-2-2b & 502 & 41.25 & 181 [167--194] & 464 & 280 [249--286] \\
\hline
gemma-2-9b & 524 & 47.5 & 170 [117.5--278] & \textbf{260} & 362 [334--402] \\
\hline
gpt2 & 2\,576 & 71.5 & 156 [102.5--452] & 1\,528 & 49 [30.12--73.5] \\
\hline
Meta-Llama-3-8B & 316 & 7.22 & 7.38 [6.5--10.62] & 235 & 14.12 [12.5--17.5] \\
\hline
llama-2-13b-hf & 1\,200 & 3.2 & 8.06 [3.83--12.62] & 16\,192 & 9.75 [8.69--10.69] \\
\hline
llama-2-7b-hf & 2\,432 & 4.34 & 5.72 [5.12--5.81] & 784 & 9.38 [9.12--10.69] \\
\hline
Muse-Glimmer-30B & 326 & 68 & 173 [149--183] & 360 & 242 [221--306] \\
\hline
phi-3-medium-4k-instruct & 19\,328 & 4.19 & 8.81 [7--15.81] & 3\,792 & 11.75 [9.88--17.62] \\
\hline
phi-3-mini-4k-instruct & 7\,552 & 6.12 & 9.94 [7.81--10.31] & 4\,000 & 14.5 [11.12--16.5] \\
\hline
resnet-34 & 63.55 & 21.08 & 50.23 [39.02--65.44] & 897 & 16.06 [15.27--23.24] \\
\hline
Mistral-7B-v0.1 & 428 & 17.5 & 37.5 [30.38--49.5] & 249 & 27.12 [23.38--44.75] \\
\hline
gpt-oss-20b & 41\,984 & 1\,920 & 2\,576 [2\,024--3\,328] & 9\,152 & 788 [576--1\,360] \\
\hline
\end{tabular}
\end{table*}

\makeatletter            
\setlength{\@fptop}{0pt}
\makeatother

\begin{table*}[t]
\centering
\small
\caption{Maximum activations for the $-g_i w_i$ selection with a 1\% top-score mask. Random controls are matched per parameter tensor; for each seed, Random retained is the complement of Random removed. Repeated observations are reported as median [minimum--maximum]; when all observations are equal, only the single value is shown. Bold marks a target removal that is not below the random median or a target retention that is not above the random median.}
\label{tab:dense-mask-non-mnist-neg_grad_x_w-1}
\begin{tabular}{|l|r|r|r|r|r|}
\hline
Model & Baseline & Top removed & Random removed & Top retained & Random retained \\
\hline
deit-small-patch16-224 & 35.5 & 20.32 & 22.79 [20.89--23.39] & \textbf{22.99} & 23.4 [17.48--26.8] \\
\hline
gemma-2-2b & 502 & 126 & 380 [233--404] & 376 & 195 [132--286] \\
\hline
gemma-2-9b & 524 & 224 & 276 [251--364] & \textbf{169} & 255 [203--292] \\
\hline
gpt2 & 2\,576 & 640 & 2\,224 [556--2\,432] & 177 & 31.38 [9.12--40] \\
\hline
Meta-Llama-3-8B & 316 & 23 & 44.5 [18.62--92.5] & \textbf{12.69} & 15.75 [11.81--19.88] \\
\hline
llama-2-13b-hf & 1\,200 & 130 & 206 [99--308] & 54.25 & 7.94 [6.56--14.69] \\
\hline
llama-2-7b-hf & 2\,432 & 560 & 1\,584 [628--3\,760] & 142 & 8.81 [7.81--9.75] \\
\hline
Muse-Glimmer-30B & 326 & 99.5 & 262 [178--288] & 316 & 242 [229--326] \\
\hline
phi-3-medium-4k-instruct & 19\,328 & 108.5 & 198 [166--1\,600] & 4\,512 & 12.44 [9.56--23.5] \\
\hline
phi-3-mini-4k-instruct & 7\,552 & 81.5 & 676 [99--2\,272] & 2\,384 & 13.94 [10.88--15.75] \\
\hline
resnet-34 & 63.55 & \textbf{419\,516} & 115.3 [56.54--140.2] & 1\,890\,934 & 12.85 [10.07--14.73] \\
\hline
Mistral-7B-v0.1 & 428 & 72.5 & 114.5 [90.5--211] & 60.75 & 22.25 [19.75--34.5] \\
\hline
gpt-oss-20b & 41\,984 & \textbf{20\,096} & 5\,984 [3\,936--6\,464] & 3\,936 & 344 [296--648] \\
\hline
\end{tabular}
\end{table*}

\begin{table*}[t]
\centering
\small
\caption{Maximum absolute activations for the $|w_i|$ selection with a 0.1\% top-score mask for MNIST models. Random controls are matched per parameter tensor; for each seed, Random retained is the complement of Random removed. Repeated observations are reported as median [minimum--maximum]; when all observations are equal, only the single value is shown. Bold marks a target removal that is not below the random median or a target retention that is not above the random median.}
\label{tab:dense-mask-mnist-abs_w-0p1}
\begin{tabular}{|l|r|r|r|r|r|}
\hline
Parameters & Baseline & Top removed & Random removed & Top retained & Random retained \\
\hline
Adam, lr=0.001, acc=0.7 & 2.93 [2.66--3.06] & 2.63 [2.51--2.8] & 2.89 [2.57--3.07] & \textbf{0 [0--0.0786]} & 0 [0--0.0761] \\
\hline
Adam, lr=0.001, acc=0.8 & 6.3 [5.23--8.85] & 5.88 [4.97--7.67] & 6.28 [5.07--8.87] & \textbf{0 [0--0.0836]} & 0 [0--0.076] \\
\hline
Adam, lr=0.01, acc=0.7 & 10.46 [7.9--12.16] & 9.71 [7.46--10.5] & 10.34 [7.55--12.16] & 0.255 [0.122--0.562] & 0.0729 [0--0.121] \\
\hline
Adam, lr=0.01, acc=0.8 & 11.11 [8.3--17.57] & 10.45 [7.67--16.09] & 11.07 [7.98--17.59] & 0.782 [0.597--1.33] & 0.116 [0.0841--0.191] \\
\hline
Sgd, lr=0.001, acc=0.7 & 2.58 [2.28--3.65] & 1.85 [1.75--2.16] & 2.33 [2.05--3.46] & 0.149 [0.12--0.172] & 0.0665 [0.0279--0.151] \\
\hline
Sgd, lr=0.001, acc=0.8 & 5.1 [4.18--5.41] & 2.56 [2.27--2.83] & 4.84 [3.46--5.29] & 0.176 [0.138--0.201] & 0.099 [0.0201--0.186] \\
\hline
Sgd, lr=0.01, acc=0.7 & 2.27 [1.56--3.54] & 1.84 [1.46--2.16] & 2.18 [1.46--3.37] & 0.131 [0.118--0.175] & 0.0659 [0.0377--0.153] \\
\hline
Sgd, lr=0.01, acc=0.8 & 5.07 [4.1--6.08] & 2.55 [2.28--2.79] & 4.86 [3.39--5.85] & 0.176 [0.149--0.202] & 0.0978 [0.02--0.187] \\
\hline
\end{tabular}
\end{table*}

\begin{table*}[t]
\centering
\small
\caption{Maximum absolute activations for the $|w_i|$ selection with a 1\% top-score mask for MNIST models. Random controls are matched per parameter tensor; for each seed, Random retained is the complement of Random removed. Repeated observations are reported as median [minimum--maximum]; when all observations are equal, only the single value is shown. Bold marks a target removal that is not below the random median or a target retention that is not above the random median.}
\label{tab:dense-mask-mnist-abs_w-1}
\begin{tabular}{|l|r|r|r|r|r|}
\hline
Parameters & Baseline & Top removed & Random removed & Top retained & Random retained \\
\hline
Adam, lr=0.001, acc=0.7 & 2.93 [2.66--3.06] & 2.06 [1.93--2.24] & 2.62 [2.31--2.94] & 0.0755 [0.0711--0.0786] & 0.062 [0.0454--0.0753] \\
\hline
Adam, lr=0.001, acc=0.8 & 6.3 [5.23--8.85] & 3.43 [2.75--4.15] & 5.8 [4.5--8.28] & 0.0821 [0.0789--0.0836] & 0.0622 [0.0455--0.0812] \\
\hline
Adam, lr=0.01, acc=0.7 & 10.46 [7.9--12.16] & 6.43 [5.97--7.07] & 9.34 [7.36--11.66] & 0.952 [0.65--1.24] & 0.175 [0.106--0.309] \\
\hline
Adam, lr=0.01, acc=0.8 & 11.11 [8.3--17.57] & 8.14 [6.61--11.87] & 10.78 [7.69--17.17] & 1.73 [1.67--2.8] & 0.271 [0.233--0.385] \\
\hline
Sgd, lr=0.001, acc=0.7 & 2.58 [2.28--3.65] & 1.85 [1.75--2.16] & 1.97 [1.75--2.96] & 0.224 [0.173--0.348] & 0.0767 [0.0631--0.158] \\
\hline
Sgd, lr=0.001, acc=0.8 & 5.1 [4.18--5.41] & 2.26 [2.19--2.51] & 3.69 [2.51--4.39] & 0.479 [0.26--0.721] & 0.0929 [0.0668--0.185] \\
\hline
Sgd, lr=0.01, acc=0.7 & 2.27 [1.56--3.54] & 1.84 [1.46--2.16] & 1.87 [1.46--2.77] & 0.187 [0.157--0.346] & 0.0809 [0.0595--0.117] \\
\hline
Sgd, lr=0.01, acc=0.8 & 5.07 [4.1--6.08] & 2.23 [2.19--2.51] & 3.8 [2.44--4.8] & 0.495 [0.258--0.72] & 0.106 [0.0703--0.198] \\
\hline
\end{tabular}
\end{table*}

\begin{table*}[t]
\centering
\small
\caption{Maximum absolute activations for the $|w_i|$ selection with a 5\% top-score mask for MNIST models. Random controls are matched per parameter tensor; for each seed, Random retained is the complement of Random removed. Repeated observations are reported as median [minimum--maximum]; when all observations are equal, only the single value is shown. Bold marks a target removal that is not below the random median or a target retention that is not above the random median.}
\label{tab:dense-mask-mnist-abs_w-5}
\begin{tabular}{|l|r|r|r|r|r|}
\hline
Parameters & Baseline & Top removed & Random removed & Top retained & Random retained \\
\hline
Adam, lr=0.001, acc=0.7 & 2.93 [2.66--3.06] & 1.98 [1.83--2.2] & 2.16 [1.93--2.45] & 0.274 [0.0711--0.309] & 0.0731 [0.0639--0.0925] \\
\hline
Adam, lr=0.001, acc=0.8 & 6.3 [5.23--8.85] & 2.4 [2.3--2.81] & 4.08 [3.32--6.06] & 0.57 [0.441--0.582] & 0.128 [0.08--0.171] \\
\hline
Adam, lr=0.01, acc=0.7 & 10.46 [7.9--12.16] & 5.35 [5.19--6.09] & 7.54 [5.93--9.03] & 1.75 [1.34--2.75] & 0.373 [0.279--0.56] \\
\hline
Adam, lr=0.01, acc=0.8 & 11.11 [8.3--17.57] & 6.61 [6.4--7.05] & 8.94 [6.54--15.23] & 3.32 [2.9--3.66] & 0.564 [0.456--0.835] \\
\hline
Sgd, lr=0.001, acc=0.7 & 2.58 [2.28--3.65] & 1.68 [1.61--1.92] & 1.85 [1.75--2.23] & 0.435 [0.2--0.676] & 0.0907 [0.071--0.162] \\
\hline
Sgd, lr=0.001, acc=0.8 & 5.1 [4.18--5.41] & 1.88 [1.86--2.1] & 2.56 [2.19--3.41] & 0.864 [0.538--1.1] & 0.117 [0.0796--0.202] \\
\hline
Sgd, lr=0.01, acc=0.7 & 2.27 [1.56--3.54] & 1.67 [1.46--1.92] & 1.84 [1.46--2.2] & 0.336 [0.208--0.646] & 0.0898 [0.0716--0.163] \\
\hline
Sgd, lr=0.01, acc=0.8 & 5.07 [4.1--6.08] & 1.96 [1.86--2.05] & 2.56 [2.19--3.47] & 0.861 [0.544--1.09] & 0.112 [0.0773--0.21] \\
\hline
\end{tabular}
\end{table*}

\begin{table*}[t]
\centering
\small
\caption{Maximum activations for the $|g_i w_i|$ selection with a 0.1\% top-score mask for MNIST models. Random controls are matched per parameter tensor; for each seed, Random retained is the complement of Random removed. Repeated observations are reported as median [minimum--maximum]; when all observations are equal, only the single value is shown. Bold marks a target removal that is not below the random median or a target retention that is not above the random median.}
\label{tab:dense-mask-mnist-abs_grad_x_w-0p1}
\begin{tabular}{|l|r|r|r|r|r|}
\hline
Parameters & Baseline & Top removed & Random removed & Top retained & Random retained \\
\hline
Adam, lr=0.001, acc=0.7 & 2.93 [2.66--3.06] & \textbf{3.2 [2.35--3.88]} & 2.7 [2.25--3.08] & 0.0541 [0.0407--0.0585] & 0.0426 [0.00951--0.0585] \\
\hline
Adam, lr=0.001, acc=0.8 & 6.3 [5.23--8.85] & \textbf{6.93 [5.57--9.27]} & 5.93 [4.53--8.95] & 0.031 [0--0.0549] & 0.0278 [0--0.0641] \\
\hline
Adam, lr=0.01, acc=0.7 & 10.46 [7.9--12.16] & \textbf{10.04 [7.82--12.09]} & 9.33 [7.43--11.85] & 0.405 [0.0452--0.615] & 0.0821 [0.00764--0.138] \\
\hline
Adam, lr=0.01, acc=0.8 & 11.11 [8.3--17.57] & \textbf{11.1 [8.24--16.81]} & 10.8 [6.98--17] & 0.661 [0.572--1.57] & 0.105 [0.0708--0.177] \\
\hline
Sgd, lr=0.001, acc=0.7 & 2.58 [2.28--3.65] & 2.07 [1.78--3.23] & 2.3 [1.98--3.48] & 0.149 [0.115--0.216] & 0.0912 [0.049--0.151] \\
\hline
Sgd, lr=0.001, acc=0.8 & 5.1 [4.18--5.41] & \textbf{5.68 [4.08--6.15]} & 4.81 [3.32--5.27] & 0.16 [0.135--0.186] & 0.103 [0.0265--0.186] \\
\hline
Sgd, lr=0.01, acc=0.7 & 2.27 [1.56--3.54] & 2.04 [1.46--3.17] & 2.21 [1.46--3.38] & 0.135 [0.114--0.215] & 0.108 [0.0495--0.153] \\
\hline
Sgd, lr=0.01, acc=0.8 & 5.07 [4.1--6.08] & \textbf{5.7 [4.13--6.5]} & 4.84 [3.26--5.89] & 0.161 [0.133--0.187] & 0.104 [0.0272--0.187] \\
\hline
\end{tabular}
\end{table*}

\begin{table*}[t]
\centering
\small
\caption{Maximum activations for the $|g_i w_i|$ selection with a 1\% top-score mask for MNIST models. Random controls are matched per parameter tensor; for each seed, Random retained is the complement of Random removed. Repeated observations are reported as median [minimum--maximum]; when all observations are equal, only the single value is shown. Bold marks a target removal that is not below the random median or a target retention that is not above the random median.}
\label{tab:dense-mask-mnist-abs_grad_x_w-1}
\begin{tabular}{|l|r|r|r|r|r|}
\hline
Parameters & Baseline & Top removed & Random removed & Top retained & Random retained \\
\hline
Adam, lr=0.001, acc=0.7 & 2.93 [2.66--3.06] & 2.34 [1.97--2.54] & 2.45 [1.97--2.63] & 0.372 [0.257--0.483] & 0.0706 [0.0597--0.0786] \\
\hline
Adam, lr=0.001, acc=0.8 & 6.3 [5.23--8.85] & \textbf{6.73 [6.21--7.44]} & 4.34 [3.7--6.17] & 0.529 [0.461--0.713] & 0.0727 [0.0534--0.104] \\
\hline
Adam, lr=0.01, acc=0.7 & 10.46 [7.9--12.16] & \textbf{8.82 [6.61--9.42]} & 8.47 [6.74--10.71] & 1.58 [1.54--1.91] & 0.209 [0.144--0.286] \\
\hline
Adam, lr=0.01, acc=0.8 & 11.11 [8.3--17.57] & \textbf{10.96 [6.79--14.44]} & 9.78 [6.66--16.63] & 1.97 [1.7--2.61] & 0.284 [0.222--0.476] \\
\hline
Sgd, lr=0.001, acc=0.7 & 2.58 [2.28--3.65] & 1.75 [1.41--2.12] & 1.85 [1.75--2.58] & 0.689 [0.639--1.17] & 0.121 [0.068--0.163] \\
\hline
Sgd, lr=0.001, acc=0.8 & 5.1 [4.18--5.41] & \textbf{3.26 [2.19--3.76]} & 3.26 [2.46--4.27] & 1.04 [0.796--1.38] & 0.147 [0.0752--0.21] \\
\hline
Sgd, lr=0.01, acc=0.7 & 2.27 [1.56--3.54] & 1.75 [1.21--2.14] & 1.84 [1.43--2.57] & 0.686 [0.573--1.17] & 0.121 [0.0761--0.159] \\
\hline
Sgd, lr=0.01, acc=0.8 & 5.07 [4.1--6.08] & \textbf{3.59 [2.19--4.44]} & 3.42 [2.34--4.3] & 1.02 [0.802--1.35] & 0.153 [0.0753--0.21] \\
\hline
\end{tabular}
\end{table*}

\begin{table*}[t]
\centering
\small
\caption{Maximum activations for the $|g_i w_i|$ selection with a 5\% top-score mask for MNIST models. Random controls are matched per parameter tensor; for each seed, Random retained is the complement of Random removed. Repeated observations are reported as median [minimum--maximum]; when all observations are equal, only the single value is shown. Bold marks a target removal that is not below the random median or a target retention that is not above the random median.}
\label{tab:dense-mask-mnist-abs_grad_x_w-5}
\begin{tabular}{|l|r|r|r|r|r|}
\hline
Parameters & Baseline & Top removed & Random removed & Top retained & Random retained \\
\hline
Adam, lr=0.001, acc=0.7 & 2.93 [2.66--3.06] & 1.97 [1.76--2.12] & 2.2 [1.92--2.39] & 0.975 [0.834--1.22] & 0.142 [0.117--0.182] \\
\hline
Adam, lr=0.001, acc=0.8 & 6.3 [5.23--8.85] & 3.27 [3.06--4.64] & 3.93 [3.23--5.28] & 1.2 [1.1--1.6] & 0.178 [0.142--0.264] \\
\hline
Adam, lr=0.01, acc=0.7 & 10.46 [7.9--12.16] & 6.52 [6.09--7.81] & 6.7 [5.88--8.74] & 3.23 [2.58--4.5] & 0.491 [0.368--0.603] \\
\hline
Adam, lr=0.01, acc=0.8 & 11.11 [8.3--17.57] & \textbf{7.77 [6.79--10.57]} & 7.59 [6.39--11.43] & 4.51 [3.37--6.21] & 0.683 [0.514--0.864] \\
\hline
Sgd, lr=0.001, acc=0.7 & 2.58 [2.28--3.65] & 1.29 [1.08--1.51] & 1.8 [1.65--2.17] & 1.25 [1.11--1.75] & 0.156 [0.13--0.188] \\
\hline
Sgd, lr=0.001, acc=0.8 & 5.1 [4.18--5.41] & 1.78 [1.69--2.22] & 2.49 [2.13--3.13] & 1.91 [1.55--2.29] & 0.192 [0.15--0.25] \\
\hline
Sgd, lr=0.01, acc=0.7 & 2.27 [1.56--3.54] & 1.15 [0.915--1.47] & 1.81 [1.33--2.17] & 1.25 [1.04--1.79] & 0.15 [0.131--0.178] \\
\hline
Sgd, lr=0.01, acc=0.8 & 5.07 [4.1--6.08] & 2.08 [1.72--2.14] & 2.47 [2.16--3.4] & 1.88 [1.56--2.53] & 0.189 [0.154--0.214] \\
\hline
\end{tabular}
\end{table*}

\begin{table*}[t]
\centering
\small
\caption{Maximum activations for the $-g_i w_i$ selection with a 0.1\% top-score mask for MNIST models. Random controls are matched per parameter tensor; for each seed, Random retained is the complement of Random removed. Repeated observations are reported as median [minimum--maximum]; when all observations are equal, only the single value is shown. Bold marks a target removal that is not below the random median or a target retention that is not above the random median.}
\label{tab:dense-mask-mnist-neg_grad_x_w-0p1}
\begin{tabular}{|l|r|r|r|r|r|}
\hline
Parameters & Baseline & Top removed & Random removed & Top retained & Random retained \\
\hline
Adam, lr=0.001, acc=0.7 & 2.93 [2.66--3.06] & \textbf{3.57 [2.42--4.1]} & 2.7 [2.25--3.03] & 0.0541 [0.022--0.0702] & 0.0387 [0.00105--0.0593] \\
\hline
Adam, lr=0.001, acc=0.8 & 6.3 [5.23--8.85] & \textbf{7.42 [6.3--10.47]} & 5.93 [4.53--9.02] & 0.0528 [0--0.0641] & 0.00974 [0--0.0549] \\
\hline
Adam, lr=0.01, acc=0.7 & 10.46 [7.9--12.16] & \textbf{10.46 [7.62--12.06]} & 9.58 [7.61--12.02] & 0.616 [0.394--1.02] & 0.0805 [0.0452--0.131] \\
\hline
Adam, lr=0.01, acc=0.8 & 11.11 [8.3--17.57] & \textbf{11.12 [7.97--16.98]} & 11 [7.22--17.47] & 0.992 [0.744--1.83] & 0.116 [0.0829--0.208] \\
\hline
Sgd, lr=0.001, acc=0.7 & 2.58 [2.28--3.65] & 1.99 [1.75--3.08] & 2.36 [1.9--3.47] & 0.152 [0.115--0.325] & 0.0817 [0.0327--0.138] \\
\hline
Sgd, lr=0.001, acc=0.8 & 5.1 [4.18--5.41] & \textbf{5.74 [4.26--6.24]} & 4.84 [3.55--5.37] & 0.176 [0.139--0.27] & 0.097 [0.0172--0.169] \\
\hline
Sgd, lr=0.01, acc=0.7 & 2.27 [1.56--3.54] & 1.95 [1.46--3] & 2.17 [1.46--3.38] & 0.151 [0.114--0.323] & 0.0762 [0.036--0.156] \\
\hline
Sgd, lr=0.01, acc=0.8 & 5.07 [4.1--6.08] & \textbf{5.73 [4.26--6.59]} & 4.92 [3.48--5.89] & 0.176 [0.163--0.27] & 0.0978 [0.0386--0.187] \\
\hline
\end{tabular}
\end{table*}

\begin{table*}[t]
\centering
\small
\caption{Maximum activations for the $-g_i w_i$ selection with a 1\% top-score mask for MNIST models. Random controls are matched per parameter tensor; for each seed, Random retained is the complement of Random removed. Repeated observations are reported as median [minimum--maximum]; when all observations are equal, only the single value is shown. Bold marks a target removal that is not below the random median or a target retention that is not above the random median.}
\label{tab:dense-mask-mnist-neg_grad_x_w-1}
\begin{tabular}{|l|r|r|r|r|r|}
\hline
Parameters & Baseline & Top removed & Random removed & Top retained & Random retained \\
\hline
Adam, lr=0.001, acc=0.7 & 2.93 [2.66--3.06] & \textbf{3.27 [2.07--4.52]} & 2.47 [1.97--2.68] & 0.605 [0.452--0.679] & 0.0682 [0.0584--0.0918] \\
\hline
Adam, lr=0.001, acc=0.8 & 6.3 [5.23--8.85] & \textbf{7.7 [6.58--9.77]} & 4.96 [3.98--7.36] & 0.69 [0.57--0.79] & 0.0874 [0.0574--0.11] \\
\hline
Adam, lr=0.01, acc=0.7 & 10.46 [7.9--12.16] & \textbf{9.54 [6.09--10.21]} & 8.71 [6.95--11.26] & 1.97 [1.36--2.46] & 0.22 [0.156--0.287] \\
\hline
Adam, lr=0.01, acc=0.8 & 11.11 [8.3--17.57] & \textbf{10.97 [6.79--15.09]} & 10.36 [6.7--16.56] & 3.04 [2.01--4.2] & 0.287 [0.215--0.418] \\
\hline
Sgd, lr=0.001, acc=0.7 & 2.58 [2.28--3.65] & \textbf{1.99 [1.68--2.5]} & 1.85 [1.75--2.88] & 0.847 [0.735--1.32] & 0.1 [0.0716--0.167] \\
\hline
Sgd, lr=0.001, acc=0.8 & 5.1 [4.18--5.41] & \textbf{4.18 [3.77--4.74]} & 3.71 [2.47--4.46] & 1.26 [0.903--1.56] & 0.123 [0.0774--0.199] \\
\hline
Sgd, lr=0.01, acc=0.7 & 2.27 [1.56--3.54] & \textbf{2.02 [1.11--2.49]} & 1.84 [1.43--2.83] & 0.758 [0.666--1.33] & 0.0988 [0.0645--0.159] \\
\hline
Sgd, lr=0.01, acc=0.8 & 5.07 [4.1--6.08] & \textbf{4.13 [3.84--5.26]} & 3.84 [2.48--4.95] & 1.26 [0.933--1.55] & 0.126 [0.0796--0.195] \\
\hline
\end{tabular}
\end{table*}

\begin{table*}[t]
\centering
\small
\caption{Maximum activations for the $-g_i w_i$ selection with a 5\% top-score mask for MNIST models. Random controls are matched per parameter tensor; for each seed, Random retained is the complement of Random removed. Repeated observations are reported as median [minimum--maximum]; when all observations are equal, only the single value is shown. Bold marks a target removal that is not below the random median or a target retention that is not above the random median.}
\label{tab:dense-mask-mnist-neg_grad_x_w-5}
\begin{tabular}{|l|r|r|r|r|r|}
\hline
Parameters & Baseline & Top removed & Random removed & Top retained & Random retained \\
\hline
Adam, lr=0.001, acc=0.7 & 2.93 [2.66--3.06] & \textbf{3.96 [2.42--4.5]} & 2.21 [1.86--2.46] & 2.04 [1.83--2.96] & 0.169 [0.124--0.208] \\
\hline
Adam, lr=0.001, acc=0.8 & 6.3 [5.23--8.85] & \textbf{7.61 [6.26--10.78]} & 3.86 [3.21--5.59] & 3.14 [3.04--3.87] & 0.202 [0.16--0.266] \\
\hline
Adam, lr=0.01, acc=0.7 & 10.46 [7.9--12.16] & 6.4 [5.99--6.83] & 7.24 [5.89--8.94] & 4.26 [2.25--6.05] & 0.481 [0.4--0.747] \\
\hline
Adam, lr=0.01, acc=0.8 & 11.11 [8.3--17.57] & \textbf{7.69 [6.79--9.91]} & 7.63 [6.37--12.15] & 9.79 [7.6--12.88] & 0.642 [0.528--0.788] \\
\hline
Sgd, lr=0.001, acc=0.7 & 2.58 [2.28--3.65] & \textbf{2.01 [1.86--2.81]} & 1.79 [1.64--2.32] & 2.43 [1.94--2.78] & 0.185 [0.131--0.229] \\
\hline
Sgd, lr=0.001, acc=0.8 & 5.1 [4.18--5.41] & \textbf{4.71 [4.36--5.72]} & 2.9 [2.2--3.96] & 4.2 [3.73--4.71] & 0.191 [0.158--0.282] \\
\hline
Sgd, lr=0.01, acc=0.7 & 2.27 [1.56--3.54] & \textbf{1.96 [1.01--2.81]} & 1.79 [1.4--2.28] & 2.41 [1.55--2.68] & 0.181 [0.138--0.218] \\
\hline
Sgd, lr=0.01, acc=0.8 & 5.07 [4.1--6.08] & \textbf{4.79 [4.43--5.6]} & 3.03 [2.14--4.29] & 4.06 [3.62--5.16] & 0.204 [0.146--0.297] \\
\hline
\end{tabular}
\end{table*}

\end{document}